%% file: main.tex
\documentclass{article} 
\usepackage[T1]{fontenc} % T1 encoding: needed for straight double quotes (upquote) in the listing boxes
\usepackage{textcomp}
\PassOptionsToPackage{table,dvipsnames,svgnames}{xcolor}
\usepackage{iclr2027_conference,times}

\input{math_commands.tex}

\usepackage{hyperref}
\usepackage{url}
\usepackage{wrapfig}
\usepackage{graphicx}
\usepackage{amsfonts}
\usepackage{amsmath}
\usepackage{amssymb}
\usepackage{amsthm}
\usepackage{booktabs}
\usepackage{multirow}
\usepackage[table]{xcolor} % PAIR-style gray table bands and highlighted method rows

\usepackage[most]{tcolorbox}
\tcbuselibrary{breakable,skins,listings}

\definecolor{DecBlueBack}{HTML}{F5F9FF}
\definecolor{DecBlueFrame}{HTML}{2D5DA8}
\definecolor{DecGrayBack}{HTML}{F8F8F8}
\definecolor{DecGrayFrame}{HTML}{B8B8B8}
\definecolor{DecGreenBack}{HTML}{F6FFF8}
\definecolor{DecGreenFrame}{HTML}{2E7D32}
\definecolor{DecRedBack}{HTML}{FFF6F6}
\definecolor{DecRedFrame}{HTML}{B03A3A}
\definecolor{DecVioletBack}{HTML}{FAF7FF}
\definecolor{DecVioletFrame}{HTML}{6A3D9A}

\newtcblisting{decPromptBox}[1]{
  enhanced, breakable, listing only,
  colback=DecBlueBack, colframe=DecBlueFrame,
  colbacktitle=DecBlueFrame, coltitle=white,
  title={#1}, fonttitle=\bfseries\small,
  boxrule=0.6pt, arc=2pt,
  left=6pt, right=6pt, top=5pt, bottom=5pt,
  listing options={
    basicstyle=\ttfamily\scriptsize,
    breaklines=true, breakatwhitespace=false,
    columns=fullflexible, keepspaces=true,
    showstringspaces=false, upquote=true
  }
}

\newtcolorbox{decDetailBox}[1]{
  enhanced, breakable,
  colback=DecGrayBack, colframe=DecGrayFrame,
  coltitle=black, title={#1}, fonttitle=\bfseries\small,
  boxrule=0.5pt, arc=2pt, fontupper=\small,
  left=6pt, right=6pt, top=5pt, bottom=5pt
}

\newtcolorbox{decProvenanceBox}[1]{
  enhanced, breakable,
  colback=DecGreenBack, colframe=DecGreenFrame,
  colbacktitle=DecGreenFrame, coltitle=white,
  title={#1}, fonttitle=\bfseries\small,
  boxrule=0.6pt, arc=2pt, fontupper=\small,
  left=6pt, right=6pt, top=5pt, bottom=5pt
}

\newtcolorbox{decCautionBox}[1]{
  enhanced, breakable,
  colback=DecRedBack, colframe=DecRedFrame,
  colbacktitle=DecRedFrame, coltitle=white,
  title={#1}, fonttitle=\bfseries\small,
  boxrule=0.6pt, arc=2pt, fontupper=\small,
  left=6pt, right=6pt, top=5pt, bottom=5pt
}

\newtcolorbox{decSpecBox}[1]{
  enhanced, breakable,
  colback=DecVioletBack, colframe=DecVioletFrame,
  colbacktitle=DecVioletFrame, coltitle=white,
  title={#1}, fonttitle=\bfseries\small,
  boxrule=0.6pt, arc=2pt, fontupper=\small\ttfamily,
  left=6pt, right=6pt, top=5pt, bottom=5pt
}

\newtcblisting{decSpecListing}[1]{
  enhanced, breakable, listing only,
  colback=DecVioletBack, colframe=DecVioletFrame,
  colbacktitle=DecVioletFrame, coltitle=white,
  title={#1}, fonttitle=\bfseries\small,
  boxrule=0.6pt, arc=2pt,
  left=6pt, right=6pt, top=5pt, bottom=5pt,
  listing options={
    basicstyle=\ttfamily\small,
    breaklines=true, breakatwhitespace=false,
    columns=fullflexible, keepspaces=true,
    showstringspaces=false, upquote=true
  }
}

\newtheorem{remark}{Remark}

\title{A Deconfounded Memory Mechanism for Machine Learning Engineer Agent Systems}

\author{%
Yinhan He$^{1}$, Cassie Dong$^{2}$\thanks{Corresponding author.}, Wendy Zheng$^{1}$, Zaiyi Zheng$^{1}$, Lifeng Wang$^{2}$, Renjie Song$^{2}$, Daqi Pei$^{2}$, \\
\bfseries Zexin Zhuang$^{2}$, Jin Zhu$^{2}$, Ziliu Li$^{2}$, Liang Wu$^{3}$, Jundong Li$^{1}$\thanks{Corresponding author.}, Santanu Kolay$^{2}$, Vivek Bitla$^{2}$, \\
\bfseries Zhen Chen$^{2}$, Sandeep Pandey$^{2}$, Luke Simon$^{2}$ \\
\normalfont $^{1}$University of Virginia \quad $^{2}$Meta \quad $^{3}$Nokia
}

\iclrfinalcopy % non-anonymous preprint: shows authors, removes line numbers
\begin{document}
\newtheorem{definition}{Definition}
\newtheorem{problem}{Problem}
\maketitle
\lhead{Preprint} % overrides the ICLR "Published as..." header for the arXiv version

\begin{abstract}
The memory mechanisms of large language model (LLM)-based agents enable cross-episode self-improvement, expanding their ability to automate the end-to-end process of machine learning (ML) research and development (R\&D). However, existing ML engineer agents typically promote or demote hypotheses in memory based on the final outcome of the episode in which they are tested. Such outcome-based memory updates are highly confounded: a negative outcome may result from factors unrelated to the hypothesis itself, causing valid hypotheses to be incorrectly demoted and permanently excluded from subsequent research. We refer to genuinely valid hypotheses that receive a confounded negative outcome in an R\&D episode as false-negative hypotheses. In this paper, we propose DEC-MEM, a principled memory mechanism for deconfounding episode outcomes. When an R\&D episode yields a negative outcome, DEC-MEM first counterfactually probes the episode to identify the causes of the outcome, collecting thorough evidence within a minimal computational budget. We then employ a write policy that stores each hypothesis together with the attributed causes of the outcome and supporting evidence to guide future R\&D episodes. During memory retrieval in future episodes, we rank stored memory items using a novel metric that uncovers items associated with confounded negative outcomes, giving their hypotheses an opportunity to be re-examined rather than permanently discarded. In addition, we propose novel evaluation metrics to quantify how well a memory mechanism identifies false-negative hypotheses and re-examines them in later episodes. Extensive experiments across R\&D streams show that DEC-MEM identifies false-negative hypotheses more effectively than state-of-the-art baselines and improves cumulative R\&D performance by re-examining these hypotheses. Our code is available at \url{https://github.com/YinhanHe123/ICLR2027-DEC-MEM-Official-Code}.
\end{abstract}

\section{Introduction}
\label{sec: introduction}
Recent advances in large language models (LLMs)~\citep{naveed2025comprehensive, zhao2026survey} have enabled LLM-based agents to act as machine learning (ML) engineers~\citep{takallou2026llms, gu2026large, jiang2025aide} and automate the process of ML research and development (R\&D). Given an ML task, these agents can conduct a sequence of R\&D episodes, each consisting of hypothesis proposal, code implementation and execution, and performance evaluation~\citep{chan2025mle, wijk2025rebench, starace2025paperbench}. To improve R\&D performance across episodes, ML engineer agents maintain a memory of previous hypotheses and experimental outcomes, from which relevant experiences are retrieved to guide subsequent research~\citep{zhao2024expel, liu2025mlmaster}.

However, existing memory mechanisms typically promote or demote a hypothesis based on the final outcome of the episode in which it is tested~\citep{shinn2023reflexion, zhao2024expel, jiang2025aide, liu2025mlmaster}. Such outcome-based updates implicitly assume that the performance of an episode reliably reflects hypothesis validity. 
In fact, a negative episode outcome can be confounded: it may arise from an invalid hypothesis, but also from a semantically incorrect implementation, an insufficient compute budget, or an unsuitable evaluation protocol~\citep{huang2024mlagentbench, wijk2025rebench, starace2025paperbench, kon2025expbench}.
Consequently, a genuinely valid hypothesis may be incorrectly demoted after one negative outcome and never re-examined. We refer to such hypotheses as \emph{false-negative hypotheses}, and their exclusion from subsequent episodes as \emph{false-negative lock-in}.

\begin{wrapfigure}{r}{0.5\textwidth}
    \centering
    \includegraphics[width=0.5\textwidth]{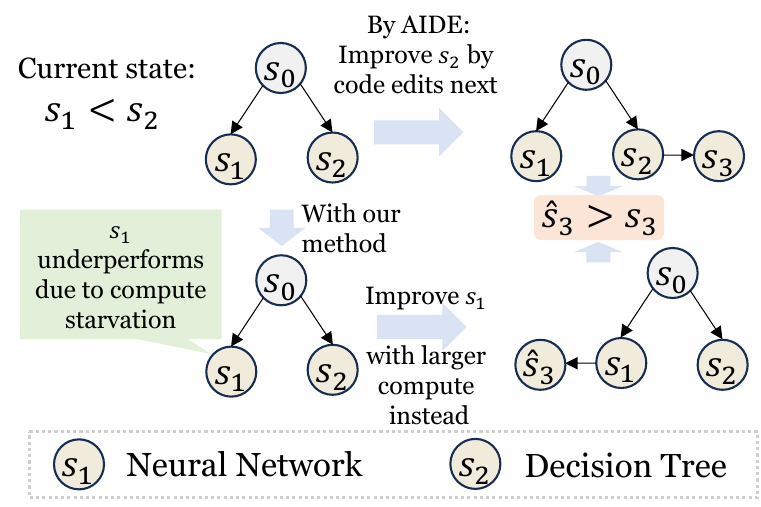}
    \caption{Demonstration of how a deconfounded memory mechanism alleviates false-negative lock-in and improves the R\&D performance of ML engineer agent systems.}
    \label{fig:concept}
\end{wrapfigure}

Here, we provide an illustrative example, shown in Fig.~\ref{fig:concept}, based on a representative ML engineer agent system named AIDE~\citep{jiang2025aide}. Generally, AIDE treats an R\&D stream as building a tree, where each node is an episode; the hypothesis for the next episode is proposed based on the hypothesis associated with the best-performing leaf node. Consider an ML task for which AIDE explores two candidate solutions. Candidate $s_1$ instantiates the hypothesis that a neural network is suitable for the task, while $s_2$ adopts a decision tree. Although the neural-network hypothesis is promising, an insufficient training budget prevents its optimization from converging, causing $s_1$ to underperform $s_2$. Since AIDE expands its search from better-performing candidates, it proceeds from $s_2$ to produce $s_3$, while the hypothesis underlying $s_1$ is unlikely to be reconsidered~\citep{jiang2025aide}.
The negative outcome of $s_1$, however, does not imply that its hypothesis is invalid. 
A desired memory mechanism should deconfound the negative outcome of $s_1$ by attributing its underperformance to the insufficient training budget, then re-examine the neural-network hypothesis with a larger budget. This produces $\hat{s}_3$, which substantially outperforms $s_3$.
Despite its urgency, addressing false-negative lock-in is non-trivial due to the following three challenges. First, the \textbf{Evidence Attribution Gap}: execution logs of the R\&D episode alone are insufficient for determining why an episode fails, since failures caused by silent code bugs, insufficient training, or inappropriate evaluation may not be clearly revealed in logs~\citep{starace2025paperbench, kon2025expbench}.
 Second, the \textbf{Writing Policy Gap}: existing memory mechanisms rarely preserve the real causes and supporting evidence associated with unsuccessful episodes~\citep{zhang2024agentmemorysurvey, jiang2025aide, liu2025mlmaster}. Even if a hypothesis is later re-examined, the agent may repeat the same mistake because the cause of its previous failure was not recorded. Third, the \textbf{Retrieval Policy Gap}: existing agents  retrieve hypotheses according to relevance and effectiveness, while neglecting false-negative hypotheses which can potentially provide significant gains
 ~\citep{park2023generative, jiang2025aide, liu2025mlmaster}.

To tackle the above challenges, we propose a novel \underline{\textbf{DEC}}onfounded \underline{\textbf{MEM}}ory (\textbf{DEC-MEM}). To address the first challenge, DEC-MEM performs causal evidence attribution after each R\&D episode. It first constructs an initial belief distribution over potential failure causes from the execution logs and then performs counterfactual probing, which modifies and re-executes a part of the episode to acquire additional evidence and an updated cause distribution.
To address the second challenge, DEC-MEM adopts an evidence-aware writing policy that stores each hypothesis  with its attributed causes and evidence. Instead of discarding a hypothesis after one negative outcome, DEC-MEM removes it only after repeated examinations consistently attribute the failures to the hypothesis itself.
% We theoretically show that, under a mild condition, this procedure makes the probability of discarding a false-negative hypothesis decrease geometrically with the number of examinations.
To address the third challenge, DEC-MEM employs an uncertainty-aware retrieval policy that balances the exploitation of effective hypotheses with the re-examination of potential false-negative ones. Specifically, part of the retrieval budget prioritizes relevance and effectiveness, while the remaining part prioritizes unexploredness and uncertainty. This design increases the opportunity for false-negative hypotheses to be re-examined while preserving memory quality. Additionally, we propose a set of evaluation metrics to characterize how well a memory mechanism can identify the real cause of a negative outcome and allow re-examination of false-negative hypotheses.

Our contributions are summarized as follows: (1) \textbf{Problem Formulation.} We formulate and investigate the novel problem of designing memory mechanisms under confounded R\&D outcomes for ML engineer agents, and propose novel metrics to study it quantitatively. (2) \textbf{Method Design.} We propose DEC-MEM, which attributes the real causes behind the negative outcomes, records hypotheses with their causes and evidence, and retrieves false-negative hypotheses for re-examination. (3) \textbf{Experimental Evaluation.} We conduct extensive experiments on ML engineer agent benchmarks, demonstrating that DEC-MEM can effectively attribute the real causes of negative R\&D outcomes and improve R\&D performance by re-examining false-negative hypotheses.
\section{Preliminaries}\label{sec: preliminaries}
We denote an R\&D stream of $T$ episodes by $\{e_t\}_{t=1}^{T}$, where the $t$-th episode is written as $e_t=(q_t,h_t,c_t,l_t,y_t)$: $q_t$ is the ML task query, $h_t$ the hypothesis, $c_t$ the code implementation, $l_t$ the episode execution log, and $y_t$ the measured performance. Let $\mathcal{M}$ denote the memory storage. Many existing ML engineer agent systems write to and retrieve from memory through
$\mathcal{M}_t = \textsf{Write}(\mathcal{M}_{t-1}, e_t)$ and
$\mathcal{R}_{t+1} = \textsf{Retrieve}(\mathcal{M}_t, q_{t+1})$, where
$\mathcal{R}_{t+1}$ is selected based on relevance to $q_{t+1}$ and outcome-based effectiveness.

% Because $y_t$ depends
% not only on the validity of $h_t$ but also on confounding factors
% $z_t$, such as implementation fidelity, compute allocation, and
% evaluation quality, this mechanism may produce a \emph{false positive},
% where an invalid hypothesis is credited as effective, or a
% \emph{false negative}, where a valid hypothesis is judged ineffective.
% The false positives remain likely to be
% retrieved because of their apparent effectiveness and can therefore be
% re-examined and recalibrated in later episodes, whereas false negatives
% are demoted and consequently deprived of the further examinations
% needed to correct their initial evaluation, resulting in
% \emph{false-negative lock-in}.

\section{Novel Metric \& Problem Definition}\label{sec: metric and problem}
% To quantify how much an ML engineer agent system suffer from the lock-in issue on the false-negative hypotheses, we propose a novel metric termed false-negative lock-in rate (FNLR) as follows
% \begin{definition}\label{def: FNLR}
%     Given a R\&D stream of $T$ episodes $\{e_t\}_{t=1}^{T}$, the set of genuinely valid ML problem-hypothesis pairs $\mathcal{V}$ (i.e., the hypothesis is valid to solve the ML problem in ground-truth) appeared in the R\&D stream, a subset $\mathcal{F}$ of $\mathcal{V}$ refers to these pairs that appeared once but never been re-proposed in the later R\&D episodes. The false-negative lock-in rate is thus defined as $\frac{|\mathcal{F}|}{|\mathcal{V}|}$.
% \end{definition}
% Besides, we also define cumulative performance gain (CPG) of the R\&D stream as xxx.
% With the definition of FNLR and CPG, we are able to define the research problem we anchor on as follows
% \begin{problem}[Memory under a Confounded Outcome Signal]
% Given a stream of episodes $\{e_t\}_{t=1}^{T}$ in which the outcome signal
% $y_t$ is confounded across causes $z_t$, the objective is to design
% $\textsf{Write}$ and $\textsf{Retrieve}$ such that the FNLR is
% minimized, while the CPG is improved.
% \end{problem}
We introduce the false-negative F1 (FNF1) and lock-in rate (FNLR) to quantify the extent to which an ML engineer agent can detect if the negative outcome of an episode is confounded and if it permanently excludes valid hypotheses after observing the confounded negative outcomes.

\begin{definition}[False-Negative Recall \& Lock-In Rate]
\label{def:fnlr}
Consider an R\&D stream $\{e_t\}_{t=1}^{T}$ and let
$\mathcal{E}_{-}=\{e_t:\text{Neg}(e_t)=1\}$ denote its negative episodes.
For each cause $z\in\mathcal{Z}=\{\mathrm{HYP},\mathrm{HNS},\mathrm{CPT},\mathrm{MSN}\}$,
compute precision $\operatorname{Prec}_z$ and recall $\operatorname{Rec}_z$
from the attributed cause $\hat z_t$ and ground-truth cause $z_t$ over
$\mathcal{E}_{-}$, and define
$
\operatorname{F1}_z
=\frac{2\operatorname{Prec}_z\operatorname{Rec}_z}
{\operatorname{Prec}_z+\operatorname{Rec}_z}.
$
The false-negative F1 (FNF1) is defined as the macro-averaged class-wise F1:
$
\operatorname{FNF1}:=\frac{1}{|\mathcal{Z}|}\sum_{z\in\mathcal{Z}}\operatorname{F1}_z.
$
Let $u=(q,h)$ denote an ML
task--hypothesis pair, and let $\operatorname{Conf}(e_t)=1$ indicate that its  outcome
is \emph{confounded negative}: the hypothesis is valid,
but the observed failure is attributed to the harness (HNS), compute
budget (CPT), or performance measurement (MSN), rather than the
hypothesis itself (HYP). Define the first confounded negative episode for $u$ as
$
\tau(u)
:=
\min\bigl\{
t\in[T] :
(q_t,h_t)=u,\;
\operatorname{Neg}(e_t)=1,\;
\operatorname{Conf}(e_t)=1
\bigr\}.
$
% with $\tau(u)=\infty$ if no such episode occurs. The eligible pairs are
% $\mathcal{U}:=\{u:\tau(u)<\infty\}$.
$u$ is locked in
if it is never re-examined after that episode:
\[
\mathcal{F}
:=
\bigl\{
u\in\mathcal{U} :
\nexists\,s>\tau(u)\text{ such that }(q_s,h_s)=u
\bigr\}.
\]
For a stream with $\mathcal{U}\neq\varnothing$, its
false-negative lock-in rate is
$
\operatorname{FNLR}
:=
\frac{|\mathcal{F}|}{|\mathcal{U}|}.
$
\end{definition}

FNF1 evaluates memory writing, measuring if the memory mechanism can identify the real cause of the negative outcome, while FNLR evaluates retrieval, measuring if genuinely valid hypotheses can be re-examined in later research episodes after their first episodes with negative outcomes.

% However, FNF1 and FNLR do not measure the resulting improvement in R\&D
% performance. We therefore
Additionally, we define cumulative performance
gain (CPG) to measure R\&D
performance. Assume that performance scores are oriented such that larger
values mean better performance, and let $y_t$ denote the observed outcome of episode $t$,
i.e.\ the change in performance of the proposed hypothesis relative to the
baseline pipeline for that episode's problem $q_t$. The CPG of an R\&D stream
is then
$
    \operatorname{CPG}
    :=
    \sum_{t=1}^{T}
    \max\left(y_t,\,0\right).
$
That is, CPG sums the effects of the episodes that have positive outcomes.
% , while episodes with a non-positive effect
% do not contribute to CPG
% .
In cases where a stream contains multiple tasks with different metric scales,
their performance scores are calculated for each task and normalized before being summed as CPG.

\begin{problem}[Memory under Confounded R\&D Outcomes]
\label{prob:confounded-memory}
Given an R\&D stream $\{e_t\}_{t=1}^{T}$ in which each outcome
$y_t$ depends jointly on the hypothesis $h_t$ and confounding causes
$z_t$, design the memory operators $\textsf{Write}$ and
$\textsf{Retrieve}$ to minimize the expected FNLR while maximizing the FNF1 and CPG under fixed memory and computational budgets:
\[
    \underset{\textsf{Write},\,\textsf{Retrieve}}{\operatorname{minimize}}
    \quad
    \mathbb{E}[\operatorname{ \, FNLR}],
    \qquad
    \underset{\textsf{Write},\,\textsf{Retrieve}}{\operatorname{maximize}}
    \quad
    \mathbb{E}[\operatorname{CPG, FNF1}].
\]
\end{problem}
\begin{remark}\label{rmk: potential_causes}
    In our work, we assume that all possible causes of the negative outcome of an R\&D episode can be attributed to one of the four causes: hypothesis (HYP), harness (HNS), compute budget (CPT), and performance measurement (MSN) following the process of an R\&D episode.
\end{remark}

\section{Methodology}\label{sec: method}
In this section, we first present an overview of the proposed DEC-MEM memory mechanism, followed by the detailed design of its three components: gathering evidence for episode failure causes, writing hypotheses as memory items, and retrieving them.
\begin{figure}
    \centering
    \includegraphics[width=\linewidth]{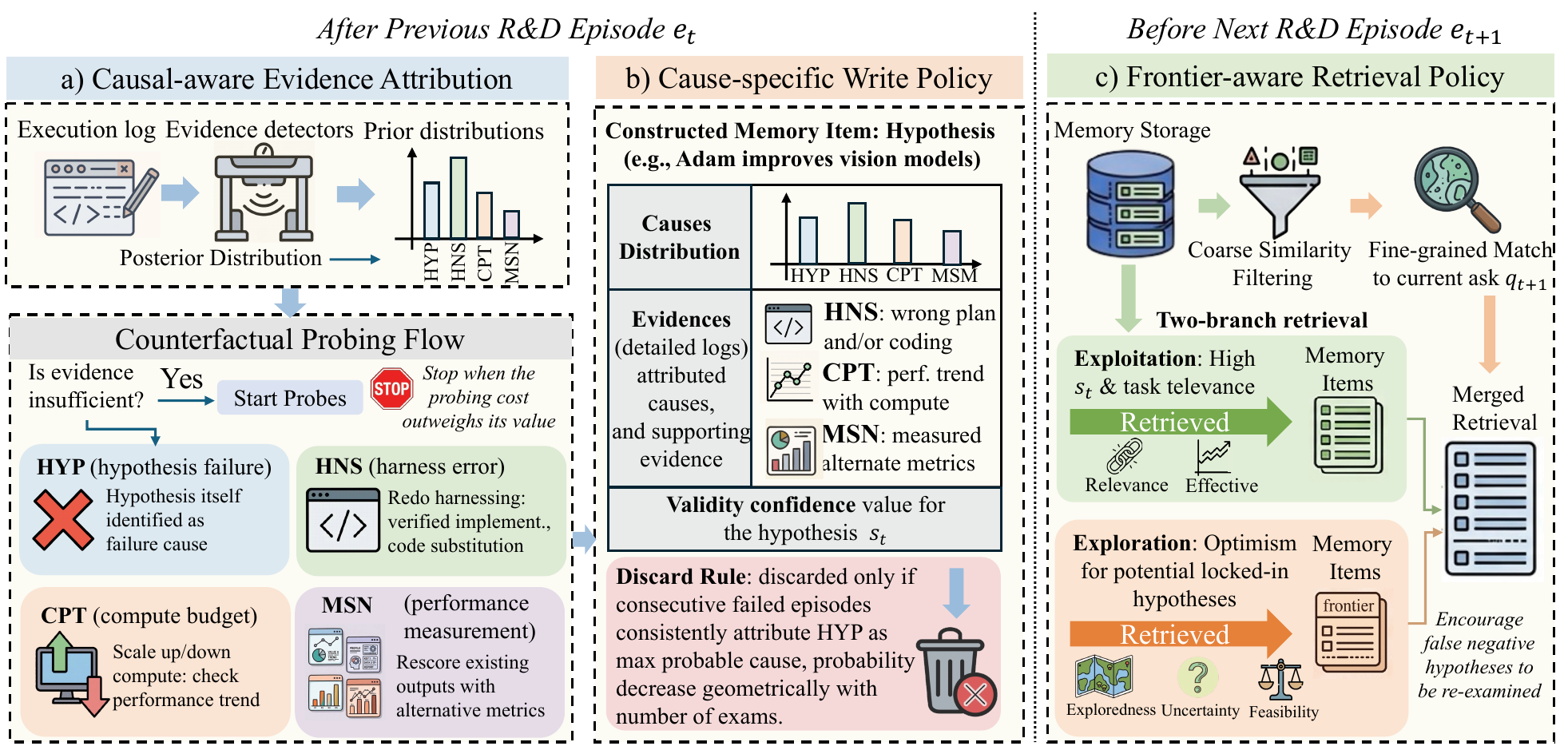}
    \caption{Overview of our proposed DEC-MEM memory mechanism.}
    \label{fig:overview}
    \vspace{-0.1in}
\end{figure}
\subsection{Overview}As shown in Fig.~\ref{fig:overview}, DEC-MEM updates memory after an R\&D episode $e_t$ and retrieves from the memory storage before the next episode $e_{t+1}$. When an episode receives a negative outcome, DEC-MEM estimates the distribution over possible causes from its execution log and, when useful, gathers further evidence through cost-aware counterfactual probes. It then stores the hypothesis with the real cause and associated evidence, so a negative outcome does not automatically demote the hypothesis. Before $e_{t+1}$, DEC-MEM retrieves both relevant hypotheses and underexplored hypotheses whose validity remains uncertain. This gives potentially false-negative hypotheses opportunities to be re-examined and thus improves the overall R\&D performance of the agent system.

\subsection{Causal-aware Cause Attribution and Evidence Acquisition}\label{subsec: evidence_acqui}
We introduce how DEC-MEM identifies the real cause of an episode with a negative outcome. Specifically, we seek evidence supporting our real cause determination from two levels of sources, namely
the execution log that the episode has produced and the counterfactual
probing experiments on the episode. This process will stop when the memory mechanism has acquired enough evidence.

\noindent\textbf{Execution Log Examination.} Since the execution log $l$ of an episode $e$ is a handy resource without the need for any additional compute, we inspect the log to build the initial belief distribution for real causes.
To extract organized evidence from the execution log, we design $k$ evidence detectors $\{d_i\}_{i=1}^k$, where each is an agent instructed with a hand-written rule to track whether the execution log matches a specific pattern, e.g., a non-finite loss, or a badly trained classifier that always outputs the same class given any input. A detector alarms, denoted by $d_i=1$, if it detects its instructed pattern when scanning the execution log.
Then, we handcraft probability values $P(d_i|z)$ specifying how likely each detector $d_i$ is to alarm given the episode $e$'s real cause $z$ based on our belief.
%
% Given the execution log detection results and the prior probability distribution $P(d_i|z)$,
Now, we can naturally write our estimated real cause distribution as $P(z|l)\propto\Pi_{i, d_i=1}P(d_i|z)$. However, the execution log is, in many cases, insufficient to identify the real failure cause, as elaborated in the evidence attribution gap in Section~\ref{sec: introduction}. Therefore, we proceed to perform counterfactual probing on the episode to acquire more precise evidence with a small amount of additional compute.

\noindent\textbf{Counterfactual Probing.}
% The execution log records what the
% episode did, not what it would have done had a condition been changed. For example, a
% compute-starved R\&D episode and a run whose hypothesis is invalid both exit cleanly with a
% negative outcome, but the execution log cannot distinguish the two causes apart.
% To identify causes unidentifiable by simply inspecting episode logs, we propose
% counterfactual probing technique.
Generally, each R\&D episode goes through
% comprises four steps:
hypothesis proposal, code implementation, code execution, and performance evaluation. These steps correspond one-to-one to the potential causes of negative outcomes of an episode: HYP, HNS, CPT, and MSN, as specified in Remark~\ref{rmk: potential_causes}. To examine a particular cause, a counterfactual probing experiment re-runs the corresponding step under an intervention that eliminates that cause, executes all subsequent steps without further intervention, and inspects the resulting execution artifacts for evidence.
% that the examined cause was responsible for the observed failure

Specifically, the counterfactual probe for HNS replaces the original code with a verified correct implementation of the hypothesis.
% that is known to produce the intended effect under the ground-truth setting.
If the episode no longer produces a negative outcome
% fails or underperforms after this substitution
,
% the result provides evidence
it indicates that the original harness
% , rather than the hypothesis itself,
causes the negative outcome.
For CPT, we vary the compute budget during code execution and examine the performance trend. We first reduce the compute budget because this probe is less costly. If the reduced-budget run performs comparably to the original episode, performance has likely already plateaued w.r.t. compute, suggesting that the original budget was sufficient. We therefore
consider CPT not a likely cause for the negative outcome.
Conversely, if the original run outperforms the reduced-budget run, performance may still improve with additional compute, motivating a scale-up probe. Improvement under the increased budget provides evidence that insufficient compute causes episode failure. Finally, the counterfactual probe for MSN re-scores the episode's existing outputs
% such as its predictions on the evaluation split,
using an alternative metric aligned with the task objective. If the episode receives a positive outcome under this metric, the result provides evidence that inappropriate performance measurement was a likely cause of the observed negative outcome.

\noindent\textbf{Sequential Evidence Selection.}
To avoid unnecessary computation, DEC-MEM adaptively determines which counterfactual probe set $\mathcal{J}$ to run and when to stop. Let $z$ denote the true cause of a negative outcome and $z'$ the attributed cause. We structure the misattribution loss $L(z',z)$ according to the consequences of an incorrect memory update: $
L(\mathrm{HYP},z)
>
L(z',\mathrm{HYP})
>
L(z',z),
$ for $z,z'\neq\mathrm{HYP}$ and $z'\neq z$, with $L(z,z)=0$. Incorrectly demoting the hypothesis incurs the greatest loss because it discards a potentially valid hypothesis. Failing to identify an invalid hypothesis incurs a smaller loss because the hypothesis remains available for re-examination. Confusing two non-hypothesis causes incurs the smallest loss because either update retains the item.

Given the current distribution $P$ over  causes of a negative outcome, inferred from the execution log, the Bayes risk of stopping probing and immediately writing to memory is
$R(P)=\min_{z'}\sum_z P(z)L(z',z).$ For each remaining probe $j$, let $u_j$ denote its outcome, $c_j$ its computational cost, and
$
P^{u_j}(z)\propto P(z)P(u_j\mid z)
$
the posterior after observing $u_j$. DEC-MEM selects the probe with the greatest expected risk reduction per unit of computation:
\begin{equation}
j^*=\arg\max_j
\frac{R(P)-\mathbb{E}_{u_j}[R(P^{u_j})]}{c_j},
\quad
\text{and stops if the maximum ratio is at most }\gamma.
\label{eq:stopping}
\end{equation}
The numerator is the value of information of probe $j$, while $\gamma$ controls the trade-off between cause attribution accuracy and computation. After probing, DEC-MEM combines the log-based prior with all observed probe outcomes with $
P(z\mid l,\mathcal{J})
\propto
P_0(z\mid l)
\prod_{j\in\mathcal{J}}P(u_j\mid z)$.

\subsection{Cause-Specific Writing Policy}\label{subsec: cause_specific_write}
% Now, DEC-MEM stores the hypothesis $h_t$ and task $q_t$ pair as a memory item with the identified the failure causes and evidences.
% % , DEC-MEM stores the hypothesis $h_t$ and task $q_t$ pair as a memory item with its accumulated evidence and validity confidence.
% Specifically,
DEC-MEM writes each memory item as $m_t=(h_t,\mathcal{E}_t,s_t),$
where $\mathcal{E}_t$ denotes the  evidence and $s_t\in[0,1]$ denotes the confidence, produced by our memory writing agent, that $h_t$ is valid.
% For each episode with a negative outcome, DEC-MEM estimates a posterior distribution $P_t(z)$ over the failure causes $\{\mathrm{HYP},\mathrm{HNS},\mathrm{CPT},\mathrm{MSN}\}$.
Although the distribution $P_t(z|l,\mathcal{J})$ over causes is maintained in the memory item to inform future R\&D episodes, the most probable cause (i.e., $\hat{z}=\arg\max_z P_t(z|l,\mathcal{J})$) determines how DEC-MEM updates the memory items to avoid high noise when they are used in future R\&D episodes.

First, when HNS is the most probable cause, DEC-MEM records the diagnosed harnessing error and its corrected implementation. Second, if CPT or MSN is the most probable cause, it records the evidence gathered from probing the compute budget or evaluation metric, respectively, while retaining the hypothesis in memory for re-examination. Note that in the first two cases, we do not reduce the hypothesis's validity confidence as the result is confounded. Finally, when HYP itself is identified as the most probable cause, we attach evidence to memory and update its validity confidence. Upon retrieval, the stored evidence can guide the agent to improve on later R\&D episodes, such as reusing a corrected implementation, adjusting the compute budget, or changing an evaluation metric.

We discard a hypothesis conservatively. Specifically, a hypothesis $h_t$ is discarded only when its validity confidence falls below a predefined threshold and it has accumulated negative evidence from episodes with negative outcomes under at least $\nu$ distinct combinations of task, model, compute budget, and evaluation metric. Requiring evidence from distinct settings reduces the chance that a single unfavorable setting causes a potentially valid hypothesis to be discarded.
\subsection{Frontier-Aware Retrieval Policy}
Before the next episode $e_{t+1}$, DEC-MEM retrieves both task-relevant hypotheses with high validity confidence and the hypotheses that may have been overlooked after confounded negative outcomes. Given task query $q_{t+1}$ and retrieval budget $B$, it first filters memory items by compatibility with the task's problem type and data modality. An \textit{exploitation branch} then selects $B/2$ items based on fine-grained task relevance and validity confidence $s_m$. From the remaining candidate hypotheses, an \textit{exploration branch} selects the $B/2$ items with the highest frontier scores:
$
S_{\mathrm{frontier}}(m)
= H(s_m)\left(\frac{1}{1+n_m}\right)^{\lambda}\rho(m),
$
where $H(s_m)$ is the binary entropy of validity confidence, $n_m$ is the number of pieces of evidence already collected for the hypothesis on the task, and $\lambda$ controls the preference for less-examined hypotheses. The feasibility factor $\rho(m)$ downweights candidates requiring excessive compute.
% (please refer to Appendix~\ref{app:retrieval_details} for more implementation details for $\rho(m)$).
Thus, the exploration branch prioritizes computationally feasible hypotheses whose validity remains uncertain after limited examination.
% , while accounting for how readily they can be tested.
By selecting uncertain, underexplored hypotheses, the exploration branch gives potential false-negative hypotheses chances for re-examination.
% The exploitation branch continues to supply relevant hypotheses with stronger evidence of validity.
\section{Empirical Evaluations}\label{sec:experiments}
We evaluate our proposed DEC-MEM by examining the following four research questions: \textbf{RQ1:} Does DEC-MEM alleviate false-negative lock-in, thus improving cumulative R\&D performance compared with existing memory mechanisms?  \textbf{RQ2:} How does each component of DEC-MEM contribute to its overall performance? \textbf{RQ3:} How do the probing cost coefficient $\gamma$ (in Equ.~\ref{eq:stopping}) and the hypothesis discarding threshold $\nu$ (in Section~\ref{subsec: cause_specific_write}) change the behavior of DEC-MEM? \textbf{RQ4:} Is there a case study in which DEC-MEM accurately attributes failure causes and protects valid hypotheses under confounded negative outcomes to achieve optimized R\&D performance?

\subsection{Experiment Settings}
We introduce the experiment settings. For more details, please see Appendices~\ref{app:benchmark} and \ref{app:implementation}.

\noindent\textbf{Evaluation Protocol.}
% $\text{Valid}(\cdot)$ of Definition~\ref{def:fnlr} indicating if an hypothesis can improve the ML task compared with a base pipeline, and such ground truth is available
% only where every hypothesis has been measured at correct harness at every possible computation budget and evaluation metric.
As in Definition~\ref{def:fnlr}, exact computation of FNLR requires knowing whether each hypothesis is valid.
% , as specified in Definition~\ref{def:fnlr}.
% A hypothesis is valid if it can improve the ML task over the base pipeline.
Establishing this ground truth requires evaluating the hypothesis with a correct harness under varied compute budgets and evaluation metrics.
Therefore, we first curate 12 hypotheses (half valid and half invalid) for each ML task based on a common task-specific base pipeline.
For each hypothesis associated with an ML task, we implement it correctly, evaluate it at four compute budgets using two performance metrics, and record the resulting outcomes in a table.
% We compare each result with the base pipeline evaluated under the same budget and metric, and record all results.
During the controlled evaluation, the agent system proposes from this curated hypothesis set, while its memory, attribution, and retrieval decisions remain online and affect subsequent episodes.
\\
\noindent\textbf{\textit{Remark.}} This controlled design isolates memory behavior: every candidate is evaluated with a correct implementation across multiple compute budgets and metrics, enabling exact computation of FNF1 and FNLR while preserving online memory interaction across episodes.
% (2) we do not need to redo experiments during ML engineer agents R\&D episodes, we can instead directly retrieve the evaluation performances from the saved experiment results and apply a reasonable noise as the result of that R\&D episode.

\noindent\textbf{Datasets and  Baselines.} For datasets, we carefully select eight tasks drawn from the task families
of MLE-bench Lite \citep{chan2025mle}, a representative benchmark of ML engineer agent systems. For baselines,
% we select the memory mechanisms from state-of-the-art ML engineer agent systems and from representative memory-mechanism works. Specifically,
we extract the memory mechanisms from current ML engineer agent systems AIDE~\citep{jiang2025aide}, AIRA~\citep{hambardzumyan2026aira_2}, and MLEvolve~\citep{du2026mlevolve}. Besides, we also examine representative agentic memory mechanisms Reflexion~\citep{shinn2023reflexion}, ExpeL~\citep{zhao2024expel}, A-MEM~\citep{xu2026mem}, Mem0~\citep{chhikara2025mem0}, ReasoningBank~\citep{ouyang2026reasoningbank}, and Memp~\citep{fang2026memp}.
% Each is re-implemented on a common interface and pinned by a test certifying its
% characteristic behavior, so that the comparison isolates the write and read
% policies rather than the surrounding infrastructure. The
Additionally, we compare with a baseline termed ``no-memory'' which does not have a memory mechanism across agents' R\&D episodes.

\noindent\textbf{Backbone LLMs and Evaluation Metrics.} We implement the agents with various backbone LLMs, including GPT OSS 120B~\cite{agarwal2025gpt}, Qwen 3.5 397B~\citep{team2026qwen3}, and DeepSeek-v4-pro~\citep{xu2026deepseek}. Our evaluation aims to measure false-negative lock-in and general performance of the R\&D episodes across the research stream conducted by the agents. In terms of lock-in measurement, we utilize our proposed
FNF1 and FNLR. In terms of
general performance, we adopt cumulative performance gain (CPG, defined in Section~\ref{sec: metric and problem}) and probe cost. Note that the probing cost is a normalized $[0,1]$ value
% simulated and measured in units of the estimated average computational cost of a single R\&D episode. This setup is reasonable because our focus is on evaluating the effectiveness of the memory mechanism. As long as the simulated costs
that faithfully reflects its relative computational cost.
% corresponding probing experiments.
% , we can assess whether the agents learns to minimize the total probing cost.

\subsection{Effectiveness of DEC-MEM}
\providecommand{\std}[1]{{\tiny$\pm$#1}}
\begin{table}[t]
\centering
\caption{R\&D stream performance (10 seeds) with 30 R\&D episodes per stream. 
% 10 matched seeds (30 episodes per stream, 90 streams per backbone). 
The upper methods are existing memory mechanisms for agent systems and the bottom methods are memory mechanisms extracted from ML engineer agent systems. 
The best and second-best values are highlighted in \textbf{bold} and \underline{underlining}.}
\label{tab:main-results}
\scriptsize
\setlength{\tabcolsep}{3.2pt}
\resizebox{\textwidth}{!}{%
\begin{tabular}{cccccccccc}
\toprule
\rowcolor{gray!30}
& \multicolumn{3}{c}{DeepSeek-v4-pro}
& \multicolumn{3}{c}{GPT-OSS-120B}
& \multicolumn{3}{c}{Qwen3.5 397B} \\
\cmidrule(lr){2-4}
\cmidrule(lr){5-7}
\cmidrule(lr){8-10}
Memory mechanism
& FNLR$\downarrow$ & FNF1$\uparrow$ & CPG$\uparrow$
& FNLR$\downarrow$ & FNF1$\uparrow$ & CPG$\uparrow$
& FNLR$\downarrow$ & FNF1$\uparrow$ & CPG$\uparrow$ \\
\midrule
\rowcolor{gray!15}
\textbf{DEC-MEM (Ours)}
& \textbf{0.392}\std{0.190} & \textbf{0.375}\std{0.148} & \textbf{0.396}\std{0.230}
& \textbf{0.198}\std{0.090} & \textbf{0.402}\std{0.083} & \textbf{0.509}\std{0.283}
& \textbf{0.212}\std{0.140} & \textbf{0.453}\std{0.097} & \textbf{0.487}\std{0.160} \\
No memory
& \underline{0.436}\std{0.130} & 0.100\std{0.037} & 0.201\std{0.117}
& \underline{0.375}\std{0.192} & \underline{0.110}\std{0.025} & 0.142\std{0.088}
& \underline{0.402}\std{0.154} & 0.114\std{0.029} & 0.165\std{0.105} \\
Reflexion
& 0.452\std{0.181} & 0.103\std{0.023} & 0.266\std{0.161}
& 0.518\std{0.177} & 0.088\std{0.022} & \underline{0.451}\std{0.258}
& 0.549\std{0.248} & 0.112\std{0.032} & 0.360\std{0.253} \\
Memp
& 0.582\std{0.139} & \underline{0.124}\std{0.038} & 0.185\std{0.130}
& 0.505\std{0.255} & 0.105\std{0.026} & 0.138\std{0.117}
& 0.598\std{0.173} & \underline{0.116}\std{0.019} & 0.062\std{0.045} \\
ExpeL
& 1.000\std{0.000} & 0.114\std{0.023} & 0.228\std{0.157}
& 1.000\std{0.000} & 0.102\std{0.023} & 0.327\std{0.128}
& 1.000\std{0.000} & 0.117\std{0.023} & 0.241\std{0.166} \\
Mem0
& 1.000\std{0.000} & 0.110\std{0.037} & 0.236\std{0.196}
& 1.000\std{0.000} & 0.102\std{0.029} & 0.367\std{0.165}
& 1.000\std{0.000} & 0.094\std{0.024} & \underline{0.418}\std{0.244} \\
ReasoningBank
& 1.000\std{0.000} & 0.106\std{0.019} & 0.368\std{0.224}
& 0.993\std{0.023} & \underline{0.110}\std{0.030} & 0.323\std{0.155}
& 1.000\std{0.000} & 0.115\std{0.031} & 0.389\std{0.201} \\
A-MEM
& 1.000\std{0.000} & 0.120\std{0.021} & 0.342\std{0.182}
& 1.000\std{0.000} & 0.114\std{0.016} & 0.309\std{0.203}
& 1.000\std{0.000} & \underline{0.116}\std{0.020} & 0.312\std{0.240} \\
\midrule
MLEvolve
& 0.874\std{0.124} & 0.093\std{0.031} & 0.308\std{0.172}
& 0.908\std{0.073} & 0.115\std{0.022} & 0.258\std{0.104}
& 0.940\std{0.089} & 0.119\std{0.026} & 0.371\std{0.266} \\
AIDE
& 0.891\std{0.111} & 0.103\std{0.023} & \underline{0.389}\std{0.160}
& 0.916\std{0.075} & 0.109\std{0.025} & 0.226\std{0.137}
& 0.910\std{0.109} & 0.116\std{0.028} & 0.387\std{0.250} \\
AIRA
& 0.972\std{0.066} & 0.099\std{0.025} & 0.355\std{0.202}
& 0.962\std{0.050} & 0.102\std{0.025} & 0.319\std{0.204}
& 0.982\std{0.038} & 0.116\std{0.031} & 0.292\std{0.200} \\
\bottomrule
\end{tabular}%
}
\vspace{-0.2in}
\end{table}
\begin{table}[t]
\centering
\caption{R\&D stream performance (10 seeds) under the same compute budget (experiment time for each stream and each of its episodes).  
% i.e., every memory mechanism receives the same allowance of experiment
% compute with no restriction on number of episodes for each R\&D stream.
% Note that we experiment on optimal memory mechanisms rather than all mechanisms in main Table~\ref{tab:main-results} due to limited financial budget. 
% rather than a fixed
% episode count, and DEC-MEM's probes are charged against that same allowance, so
% the number of episodes a method completes is an outcome rather than a setting.
The best and second-best values are in
\textbf{bold} and \underline{underlining}.}
\label{tab:main-results-time-fair}
\scriptsize
\setlength{\tabcolsep}{3.2pt}
\resizebox{0.8\textwidth}{!}{%
\begin{tabular}{lcccccc}
\toprule
\rowcolor{gray!30}
& \multicolumn{3}{c}{DeepSeek-v4-pro}
& \multicolumn{3}{c}{GPT-OSS-120B} \\
\cmidrule(lr){2-4}
\cmidrule(lr){5-7}
Memory mechanism
& FNLR$\downarrow$ & FNF1$\uparrow$ & CPG$\uparrow$
& FNLR$\downarrow$ & FNF1$\uparrow$ & CPG$\uparrow$ \\
\midrule
\rowcolor{gray!15}
\textbf{DEC-MEM (Ours)}
& \textbf{0.181}\std{0.159} & \textbf{0.393}\std{0.085} & \underline{0.815}\std{0.484}
& \textbf{0.281}\std{0.178} & \textbf{0.438}\std{0.151} & \textbf{0.756}\std{0.354} \\

No memory
& 0.337\std{0.119} & 0.088\std{0.025} & 0.300\std{0.104}
& 0.612\std{0.140} & 0.109\std{0.015} & 0.119\std{0.053} \\

Reflexion
& 0.328\std{0.309} & 0.118\std{0.015} & 0.629\std{0.278}
& 0.529\std{0.167} & 0.110\std{0.027} & \underline{0.649}\std{0.330} \\

Memp
& \underline{0.320}\std{0.135} & \underline{0.131}\std{0.015} & 0.589\std{0.469}
& \underline{0.513}\std{0.134} & 0.130\std{0.031} & 0.305\std{0.127} \\

ExpeL
& 0.991\std{0.019} & \underline{0.131}\std{0.024} & 0.510\std{0.265}
& 1.000\std{0.000} & \underline{0.131}\std{0.024} & 0.479\std{0.123} \\

Mem0
& 0.994\std{0.014} & 0.124\std{0.022} & \textbf{0.821}\std{0.154}
& 1.000\std{0.000} & 0.127\std{0.018} & 0.623\std{0.311} \\

ReasoningBank
& 1.000\std{0.000} & 0.128\std{0.025} & 0.604\std{0.155}
& 0.987\std{0.030} & 0.122\std{0.016} & 0.453\std{0.197} \\

\bottomrule
\end{tabular}%
}
\vspace{-0.2in}
\end{table}
\begin{wrapfigure}{r}{0.4\textwidth}
    \centering
    \includegraphics[width=0.4\textwidth]{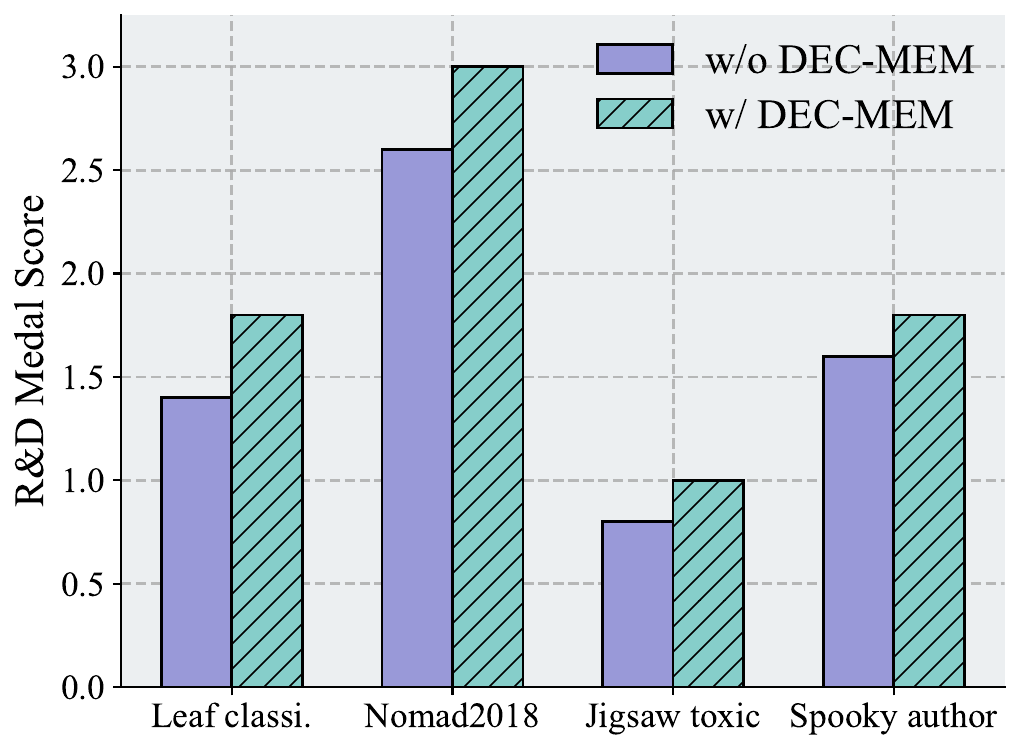}
    \caption{Performance of AIDE w/ and w/o DEC-MEM on open-world R\&D streams on four MLEBench-Lite tasks. DEC-MEM effectively improves R\&D performance of ML engineer agents.}
    \label{fig:openworld}
\end{wrapfigure}
We answer \textbf{RQ1} by comparing DEC-MEM with general-purpose memory mechanisms for agent systems and memory in existing ML engineer agents. The evaluation is along three axes. First, we compare systems over the same number of episodes, giving each the same number of opportunities to write and retrieve cross-episode memory. Second, we compare memory mechanisms under the same compute budget by limiting the time for each R\&D stream and episode. Tables~\ref{tab:main-results} and~\ref{tab:main-results-time-fair} show that DEC-MEM achieves the lowest FNLR and the highest FNF1 and CPG across almost all baselines and LLM backbones under both conditions. Third, we evaluate R\&D in open environments without providing the agents with hypothesis choices. Given financial constraints, we test one representative engineer agent AIDE~\citep{jiang2025aide} with a GPT-OSS-120B backbone~\citep{agarwal2025gpt} on four MLEbench-Lite datasets, using five seeds per task and the same time budget. We score completed streams using a medal score derived from Kaggle’s official performance metric (see Appendix~\ref{app: medal_score}). We can observe from Figure~\ref{fig:openworld} that DEC-MEM improves R\&D effectiveness on all four tasks.

\subsection{Ablation Study}
\begin{figure}[t]
    \centering
    \includegraphics[width=\textwidth]{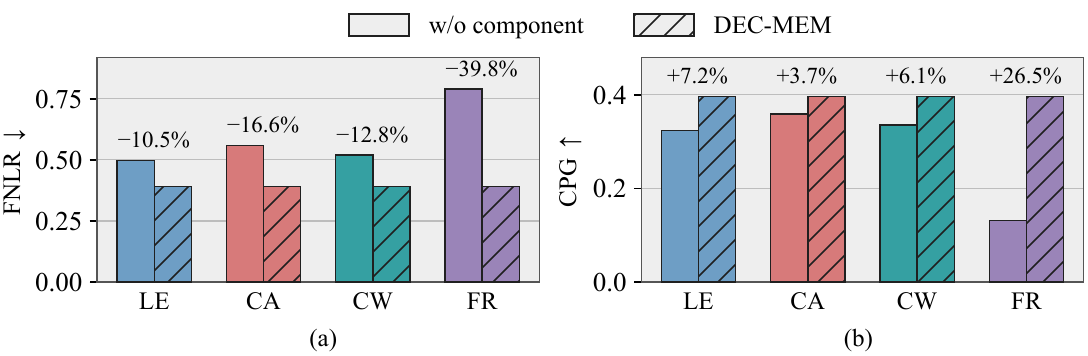}
% {Figs/ablation_results.pdf}
    \caption{Ablation results on DeepSeek-v4-pro~\citep{xu2026deepseek}, where hatched bars denote the complete DEC-MEM model. From left to right, we compare DEC-MEM with its execution log examination (LE), causal-aware attribution (CA), writing (CW) and retrieval (FR) policies ablated.}
    \label{fig:ablation}
\end{figure}

We examine \textbf{RQ2}. We ablate the major components of DEC-MEM on DeepSeek-v4-pro~\citep{xu2026deepseek}; the results are shown in Fig.~\ref{fig:ablation}. First, we skip execution log examination (LE in Fig.~\ref{fig:ablation}) or replace the causal-aware evidence acquisition module with directly prompting an LLM with the execution log (CA in Fig.~\ref{fig:ablation}) for evidence, which raises FNLR, indicating the reliability of our proposed evidence acquisition procedure. Second, removing the cause-specific memory writing policy (CW in Fig.~\ref{fig:ablation}) also increases FNLR to $0.497$ and $0.520$, respectively, showing that both strong evidence and its use in memory writing are necessary. Lastly, removing frontier-aware retrieval (FR in Fig.~\ref{fig:ablation}) causes significant R\&D degradation, increasing FNLR from $0.392$ to $0.790$ and reducing CPG from $0.396$ to $0.131$. This supports our claim that preserving a hypothesis in memory is insufficient unless unresolved hypotheses can re-enter later R\&D episodes.
% The oracle attribution variant achieves an FNLR of $0.232$ and a CPG of $0.520$, establishing that more accurate cause identification can further improve both objectives. However, removing scope splitting yields a slightly lower FNLR ($0.383$) and higher CPG ($0.481$) than the complete model. Therefore, the present results do not provide evidence that scope splitting is beneficial under this evaluation; its contribution should be reassessed on broader tasks rather than inferred from the other components.
\begin{figure}
    \centering
    \includegraphics[width=0.7\textwidth]{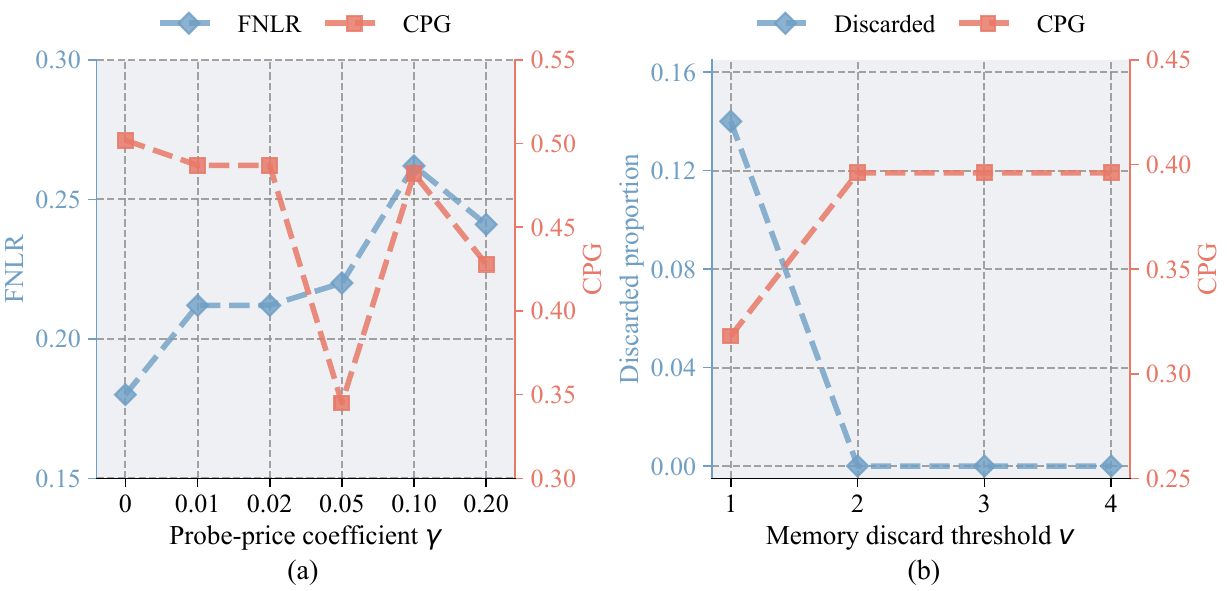}
    \caption{Parameter sensitivity of DEC-MEM. (a) Varying the probe-price coefficient $\gamma$ changes the FNLR and CPG, revealing the trade-off between additional evidence and probing cost. (b) Varying the memory-discard threshold $\nu$ improves CPG and reduces the number of hypotheses discarded.}
    \label{fig:param_ana}
    \vspace{-0.2in}
\end{figure}
\subsection{Parameter Analysis}
\begin{wrapfigure}{r}{0.5\textwidth}
% \vspace{0.2in}
    \centering
    \includegraphics[width=0.5\textwidth]{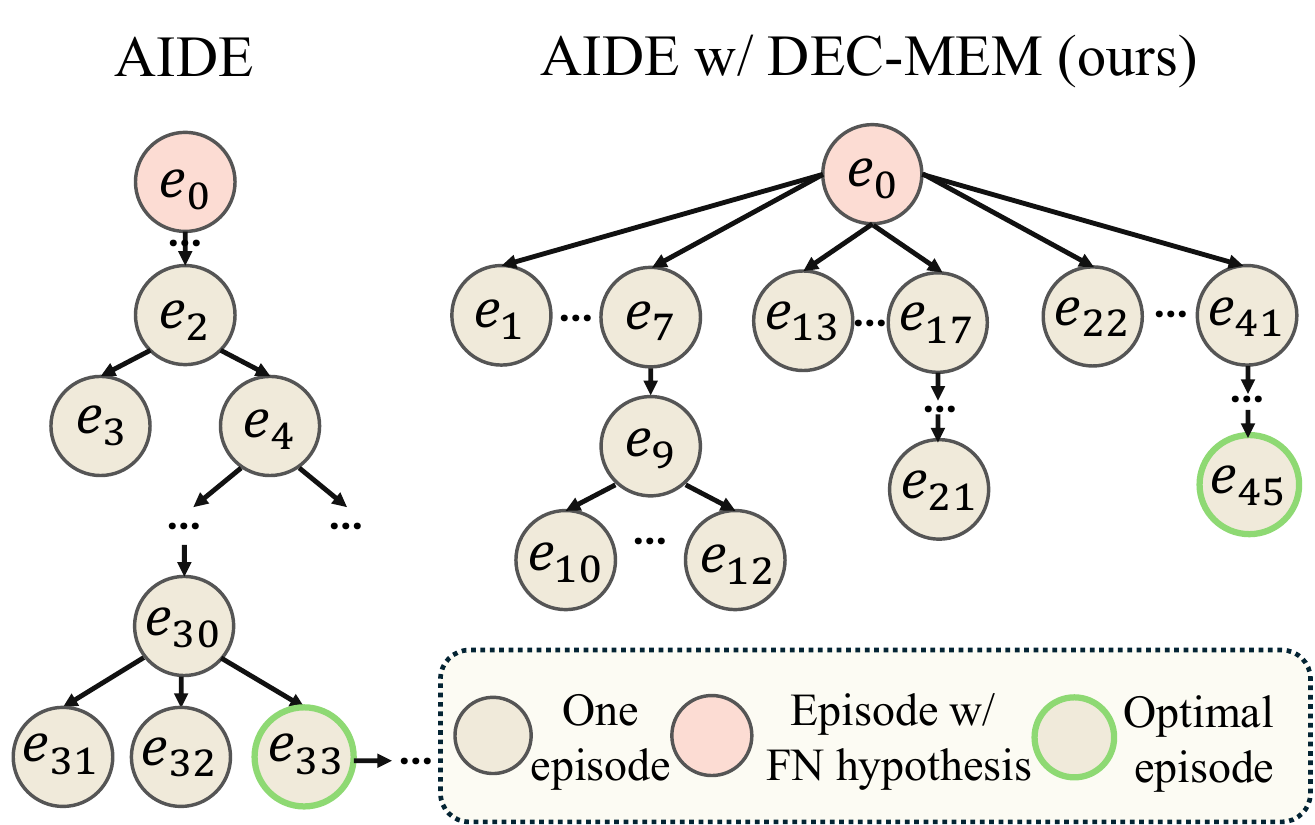}
    \caption{Case study. AIDE R\&D stream w/ and w/o DEC-MEM. DEC-MEM revisits a valid hypothesis after a harness fault, significantly improving R\&D performance.}
    \label{fig:case_study}
\end{wrapfigure}
We investigate \textbf{RQ3} by conducting R\&D streams with agents powered by a DeepSeek-v4-pro backbone~\citep{xu2026deepseek}, varying both the probing compute-cost coefficient $\gamma$ (see Section~\ref{subsec: evidence_acqui}) and the memory-discarding threshold $\nu$ (see Section~\ref{subsec: cause_specific_write}).
 $\gamma$ balances the benefit of acquiring additional evidence against its computational cost. DEC-MEM stops probing when the expected reduction in attribution risk per unit of compute falls below $\gamma$, indicating that further probing is no longer cost-effective. Consequently, as shown in Fig.~\ref{fig:param_ana} (a), a larger $\gamma$ leads to fewer probes. The resulting evidence is less sufficient for accurately attributing the causes of underperforming R\&D episodes, leading to a higher FNLR and lower CPG. The steep changes in these metrics further demonstrate the importance of appropriately tuning $\gamma$ to achieve a favorable balance between probing cost and performance. From Fig.~\ref{fig:param_ana} (b), we observe that increasing the memory discard threshold can improve CPG, as it avoids potentially useful hypotheses being discarded.
\subsection{Case Study}
 We answer \textbf{RQ4} with a case study of AIDE~\citep{jiang2025aide} powered by a DeepSeek-
v4-pro~\citep{xu2026deepseek} backbone on an MLE-Bench Lite task about online comment sentiment classification~\citep{jigsaw-toxic-comment-classification-challenge}.
% We
% run AIDE with and without DEC-MEM for 8 R\&D streams per setting, each comprising up to 60 episodes under a fixed three-hour compute budget, and
As shown in Fig.~\ref{fig:case_study}, we present two R\&D streams with and without our DEC-MEM. In the two streams, we apply the same harness fault (i.e., a silent bug) to the initial R\&D episode $e_0$. We can observe that the AIDE w/o DEC-MEM (left side) demotes the hypothesis of $e_0$ because of its negative outcome and never revisits it. However, we observe that the agent equipped with DEC-MEM can attribute the cause as non-hypothesis and revisit $e_0$ in some later episodes, and finally one branch derived from a re-examination of $e_0$ leads to substantially better performance (macro-F1 0.9192) compared to that of vanilla AIDE (macro-F1 0.8842).

% Figure~\ref{fig:case_study} shows that integrating DEC-MEM enables AIDE to achieve substantially better performance, raising macro-F1 from 0.8842 to 0.9192. Notably, vanilla AIDE proposes class-weight rebalancing early in the research stream, but its corresponding episode underperforms (0.4979) because of a silent harness fault that permuted $85\%$ of the training labels. Despite being valid, the episode is never expanded again, because AIDE expands only the node with the strongest observed outcome and a destroyed measurement can never regain that position. In contrast, DEC-MEM attributes the unsuccessful outcome to the non-hypothesis cause with $P(z\neq\mathrm{HYP})=0.9315$, retains the hypothesis together with the supporting evidence, and later surfaces it for re-examination through frontier-aware retrieval. Re-examining the hypothesis once the harness fault no longer applies yields a high performance of $0.9099$ in macro-F1, from which two further refinements reach the best-performing solution in the research stream ($0.9192$). This example illustrates how DEC-MEM prevents a valid hypothesis from being permanently excluded by a confounded negative outcome. We also have similar observations when DEC-MEM perform on other streams as well.

\section{Related Work}
\label{sec:related_work}

\noindent\textbf{Machine Learning Engineer Agents.}
LLM-based agents are used to automate machine learning (ML) research and development, including solution design, code implementation, experiment execution, and performance evaluation. 
% Benchmarks such as MLE-Bench~\citep{chan2025mle} formalize this capability through executable ML experimentation and real-world Kaggle competitions, respectively~\citep{huang2024mlagentbench,chan2025mle}. Building on these environments, 
AIDE~\citep{jiang2025aide} formulates ML engineering as tree search over code, while R\&D-Agent~\citep{yang2025rdagent} separates research from development and supports parallel exploration across candidate solutions. Recent work has moved toward more structured research processes. MLE-Ideator decouples ideation from implementation and trains the ideation component with execution-based rewards~\citep{zhang2026learning}, whereas MARS combines budget-aware search, modular implementation, and comparative reflection across candidate solutions~\citep{chen2026mars}. These systems improve how hypotheses are generated, implemented, and explored, but generally use R\&D outcome to decide which hypothesis should guide later episodes. Our work instead studies the reliability of this feedback signal and addresses cases in which implementation, resource, or evaluation failures cause a valid hypothesis to appear ineffective.

\noindent\textbf{Memory and Experience Reuse for LLM Agents.}
Memory enables LLM agents to improve without updating model parameters by storing interactions and retrieving them in later decisions. Generative Agents introduced a memory stream that combines recency, importance, and relevance with higher-level reflection~\citep{park2023generative}, while Reflexion stores verbal feedback from previous trials in an episodic buffer~\citep{shinn2023reflexion}. ExpeL extracts transferable insights from collections of successful and failed trajectories and recalls both insights and examples at inference time~\citep{zhao2024expel}. More recent memory architectures emphasize long-horizon organization and maintenance: H-Mem models temporal evolution and semantic relations through tree and graph structures~\citep{yu2026hmem}, and Infini Memory consolidates observations into maintainable topic documents that are inspected through iterative retrieval~\citep{ji2026infini}. Within ML engineering, MARS derives comparative lessons across search branches~\citep{chen2026mars}, while ML-Master 2.0 hierarchically distills transient execution traces into stable knowledge for ultra-long research streams~\citep{zhu2026ultralong}. These methods improve memory representation, consolidation, and retrieval. However, they do not explicitly separate hypothesis validity from the potentially confounded outcome of the episode in which the hypothesis was tested. DEC-MEM complements this literature by attaching attributed causes and supporting evidence to hypothesis memories and by retaining uncertain hypotheses until repeated examinations support their rejection.
\section{Conclusion}
In this work, we identify false-negative lock-in as a critical limitation of outcome-based memory mechanisms currently used in ML engineer agents. Therefore, we propose a principled deconfounded memory mechanism that attributes real causes of negative R\&D outcomes through cost-aware counterfactual probing, preserves cause-specific evidence during memory writing, and re-examines unresolved hypotheses during retrieval. Extensive experiments demonstrate that DEC-MEM consistently reduces false-negative lock-in while improving cumulative R\&D performance. Our work highlights the importance of distinguishing unsuccessful episodes from invalid hypotheses when designing memory mechanisms for self-improving ML engineer agents.
% \noindent\textbf{Failure Attribution and Agent Debugging.}
% Failure attribution seeks to identify the component or step responsible for an unsuccessful agent trajectory. Who\&When establishes this problem for LLM-based multi-agent systems and shows that step-level attribution remains substantially harder than agent-level attribution~\citep{zhang2025whowhen}. Subsequent methods improve localization through counterfactual replay and learned multi-granular attribution, as in AgenTracer~\citep{zhang2025agentracer}. Beyond passive log analysis, DoVer actively intervenes on messages or plans to verify debugging hypotheses and measures whether an intervention repairs the failed task~\citep{ma2025dover}. Recent 2026 work further strengthens the causal and observational foundations of attribution: TraceElephant evaluates diagnosis under complete, reproducible execution traces~\citep{chen2026traceelephant}, while CausalFlow uses step-level counterfactual interventions to compute causal responsibility and construct minimal repairs~\citep{bonagiri2026causalflow}. This line of work primarily localizes and repairs failures within an agent trajectory. In contrast, DEC-MEM uses targeted probes to distinguish hypothesis-level failure from implementation, resource, and evaluation causes, then propagates this attribution into cross-episode memory writing and retrieval. Its objective is therefore not only to repair the current execution, but also to prevent a confounded negative result from permanently excluding a valid research hypothesis.
\clearpage
\subsection*{AI Use Statement}
In this work, we used generative AI tools for improve the clarity, grammar, concision,
and organization of the manuscript. All of the paper's claims, methodology, experiments, and conclusions are independently developed by the authors. The LLMs evaluated as agent backbones constitute part of the experimental methodology and are reported in the corresponding experimental sections. We take responsibility for the final content of this work, including text, claims or artifacts produced with AI.

\subsection*{Ethics Statement}
This work uses public ML benchmarks and does not involve human participants, private information, or personally identifiable data. Although DEC-MEM aims to improve the reliability of autonomous ML engineer agents, such systems may still propagate erroneous hypotheses, consume substantial computational resources, or be misused in high-stakes applications. DEC-MEM does not guarantee the correctness of generated hypotheses or implementations; therefore, human oversight and independent validation remain necessary in real-world deployments.

\subsection*{Reproducibility Statement}
We provide the formulation, algorithmic components, evaluation protocol, datasets, backbone models, baselines, metrics, and hyperparameter analyses needed to reproduce our experiments in Appendix. Each main result is evaluated over multiple random seeds, and simulated probe costs are defined relative to the estimated average computation required by one R\&D episode. We will release the implementation, prompts, configurations, predetermined hypothesis sets, cached experimental outcomes, and evaluation scripts to facilitate independent reproduction.
\bibliographystyle{iclr2027_conference}
\bibliography{main}
\clearpage
\appendix

\section{Appendix Overview}
\label{app:overview}

This appendix provides additional material supporting the formulation, method,
and empirical evaluation of DEC-MEM. We first discuss limitations
of our work in Appendix~\ref{app:limitations}. We then provide further
details of causal-aware evidence attribution, cause-specific memory writing,
and frontier-aware retrieval in Appendix~\ref{app:method_details}, followed by
the theoretical analysis in Appendix~\ref{app:theory}. The construction of the
controlled R\&D benchmark is described in Appendix~\ref{app:benchmark}; the
experimental protocol and implementation details are reported in
Appendix~\ref{app:implementation}. Finally, we provide additional information
about the baselines, evaluation metrics, supplementary results, and case study
in Appendices~\ref{app:baselines}--\ref{app:case_study}.
Appendix~\ref{app:qualitative} then presents end-to-end memory traces
from recorded R\&D streams, showing the attribution, writing and
retrieval steps of a single false-negative rescue.

\section{Limitations}
\label{app:limitations}

Our study has several limitations. First, DEC-MEM organizes the causes of an
underperforming R\&D episode into four categories: an invalid hypothesis
(HYP), a harness or implementation problem (HNS), an insufficient compute
budget (CPT), and an unsuitable performance measurement protocol (MSN). This
taxonomy follows the major stages of an R\&D episode. Although it covers every
failure mode encountered in a real research environment, the granularity of the taxonomy may be limited.
Moreover, multiple causes may contribute to the same failure. DEC-MEM partially accommodates this
case by maintaining a posterior distribution over all four causes rather than
recording only a single label. Second, exact computation of the false-negative lock-in rate (FNLR) requires
ground-truth knowledge of whether a hypothesis is valid under a correct
implementation and an appropriate experimental configuration. We therefore
construct an R\&D environment from pre-executed experiments and
restrict the agent to a broad but finite candidate set. This design makes hypothesis
validity and failure causes observable for evaluation, but it does not completely
represent open-ended scientific discovery, in which the agent may generate a
previously unseen hypothesis and ground-truth validity is unavailable. Third,
to isolate memory behavior under matched conditions, we use a controlled
benchmark whose outcome table is constructed from real model fits. This design enables reproducible
comparison across many streams while preserving variation across tasks,
hypotheses, compute allocations, metrics, and injected failures. The results
therefore can more cleanly isolate the effects of memory mechanisms in ML engineering processes.

\section{Additional Method Details}
\label{app:method_details}

\subsection{Notation}
\label{app:notation}

Table~\ref{tab:appendix_notation} summarizes notation used in the method and
the appendix.
% We use the paper terminology throughout. In the released
% implementation, the internal identifiers \texttt{EXEC}, \texttt{BUDGET}, and
% \texttt{MEASURE} correspond to HNS, CPT, and MSN, respectively.
\begin{table}[t]
\centering
\small
\caption{Summary of notation used by DEC-MEM.}
\label{tab:appendix_notation}
\begin{tabular}{ll}
\toprule
\rowcolor{gray!30}
Symbol & Description \\
\midrule
$e_t=(q_t,h_t,c_t,l_t,y_t)$ & The $t$-th R\&D episode \\
$z_t\in\mathcal{Z}$ & Latent cause of an underperforming episode \\
$\mathcal{Z}$ & $\{\mathrm{HYP},\mathrm{HNS},\mathrm{CPT},\mathrm{MSN}\}$ \\
$d_i$ & Execution-log evidence detector \\
$u_j$ & Outcome of counterfactual probe $j$ \\
$c_j$ & Computation cost of probe $j$ \\
$P_t(z)$ & Cause probability assigned to $z$ \\
$\mathcal{E}_t$ & Cause-specific evidence stored with the hypothesis\\
$s_t$ & Validity confidence of the stored hypothesis \\
$L(z',z)$ & Loss of applying write operation $W_{z'}$ when the true cause is $z$ \\
$R(P)$ & Bayes risk of stopping under cause distribution $P$ \\
$\gamma$ & Probe-price coefficient \\
$\nu$ & Minimum number of qualifying unsuccessful examinations before discard \\
$B$ & Number of memory items retrieved before the next episode \\
\bottomrule
\end{tabular}
\end{table}

\subsection{Execution-Log Evidence}
\label{app:log_evidence}

The execution log provides evidence without requiring an additional model
training run. DEC-MEM applies a series of detectors (in the experiment section, there are eight) covering a comprehensive range of possible issues, including, but not limited to, out-of-memory
termination, timeout, non-finite loss, shape mismatch, empty features,
degenerate predictions, anomalous data splitting, and identical output
artifacts. Only detectors that alarm contribute a likelihood factor. This
choice avoids treating the simultaneous silence of several correlated
detectors as independent evidence for HYP.

The initial prior used in the experiments is
\begin{equation}
P_0(\mathrm{HYP})=0.40,\quad
P_0(\mathrm{HNS})=0.30,\quad
P_0(\mathrm{CPT})=0.20,\quad
P_0(\mathrm{MSN})=0.10.
\end{equation}
This deliberately non-uniform prior gives HYP substantial prior plausibility
while assigning meaningful mass to each confounding cause based on our prior knowledge about their likelihood, allowing the
controlled evaluation to test whether DEC-MEM can revise an initially
uncertain attribution using execution-log and counterfactual evidence.
For a set $\mathcal{D}_t^+$ of detectors that alarm in episode $t$, the
log-derived distribution is
\begin{equation}
P_0(z\mid l_t)
=
\frac{P_0(z)\prod_{i\in\mathcal{D}_t^+}P(d_i=1\mid z)}
{\sum_{z'\in\mathcal{Z}}P_0(z')
 \prod_{i\in\mathcal{D}_t^+}P(d_i=1\mid z')}.
\label{eq:log_posterior_app}
\end{equation}
When no detector alarms, DEC-MEM retains the initial prior.

Table~\ref{tab:log_likelihood} reports the detector alarm likelihoods used in the
evaluation given a cause $z$.
\begin{table*}[t]
\centering
\small
\caption{Likelihood $P(d_i=1\mid z)$ assigned to each execution-log detector.}
\label{tab:log_likelihood}
\begin{tabular}{lcccc}
\toprule
\rowcolor{gray!30}
Detector & HYP & HNS & CPT & MSN \\
\midrule
Out-of-memory abort & 0.02 & 0.35 & 0.55 & 0.02 \\
Timeout & 0.03 & 0.20 & 0.60 & 0.03 \\
Non-finite loss & 0.02 & 0.70 & 0.05 & 0.02 \\
Shape mismatch & 0.01 & 0.75 & 0.02 & 0.02 \\
Empty feature & 0.02 & 0.65 & 0.03 & 0.03 \\
Degenerate prediction & 0.08 & 0.45 & 0.20 & 0.30 \\
Split anomaly & 0.02 & 0.10 & 0.03 & 0.70 \\
Identical artifact hash & 0.01 & 0.90 & 0.01 & 0.01 \\
\bottomrule
\end{tabular}
\end{table*}
We note that this predefined set of likelihoods reflects our prior knowledge about the detectors' behavior and can be dynamically updated by users when more R\&D stream experiences accumulate over time.
\subsection{Counterfactual Probes and Posterior Update}
\label{app:probe_details}
DEC-MEM uses a causal-aware probing technique to collect evidence that is not
available from the original log. The HNS probe reruns the experiment after
replacing the original implementation with a verified implementation of the
same hypothesis. The CPT probe changes the compute allocation and examines the
performance trend. The MSN probe re-scores the stored predictions under an
alternative metric aligned with the task objective. A positive change after an
intervention provides evidence that the intervened cause contributed to the
original failure.

The controlled implementation separates the CPT probe into a less expensive
trend probe and a more expensive direct probe. The trend probe uses the tested
allocation together with lower allocations, fits a least-squares slope against
log allocation, and extrapolates toward the largest reachable allocation. It
fires only when the slope exceeds a noise band and the extrapolated effect is
positive. The direct probe evaluates the intervention at the next larger
allocation and fires when the measured effect becomes positive. The direct
probe is undefined when the original episode already uses the largest
allocation. Similarly, a skipped or undefined probe contributes neither a
likelihood factor nor computation cost.

% Table~\ref{tab:probe_likelihood} gives the likelihoods we used in experiments to update the cause
% distribution.
Given the current distribution $P(z)$ and an observed probe
outcome $u_j$, DEC-MEM computes
\begin{equation}
P^{u_j}(z)
=
\frac{P(z)P(u_j\mid z)}{\sum_{z'\in\mathcal{Z}}P(z')P(u_j\mid z')}.
\label{eq:probe_update_app}
\end{equation}
The outcomes of different probes are treated as conditionally independent
given the cause with $P(u_j=1\mid z)$ designed and dynamically adjusted based on prior knowledge and accumulated evidence.

% \begin{table}[t]
% \centering
% \small
% \caption{Likelihood $P(u_j=1\mid z)$ for the counterfactual probes in the
% controlled evaluation.}
% \label{tab:probe_likelihood}
% \begin{tabular}{lcccc}
% \toprule
% Probe & HYP & HNS & CPT & MSN \\
% \midrule
% HNS probe & 0.05 & 0.85 & 0.06 & 0.05 \\
% CPT trend probe & 0.14 & 0.15 & 0.55 & 0.15 \\
% CPT direct probe & 0.05 & 0.08 & 0.90 & 0.08 \\
% MSN probe & 0.07 & 0.06 & 0.10 & 0.85 \\
% \bottomrule
% \end{tabular}
% \end{table}

\subsection{Cost-Aware Sequential Evidence Selection}
\label{app:sequential_selection}

For a cause distribution $P$, the Bayes risk of stopping and applying a write
operation immediately is
\begin{equation}
R(P)=\min_{z'\in\mathcal{Z}}\sum_{z\in\mathcal{Z}}P(z)L(z',z).
\end{equation}
The asymmetric loss used in our experiments is
\begin{equation}
L(z',z)=
\begin{cases}
0, & z'=z,\\
1.0, & z'=\mathrm{HYP},\ z\neq\mathrm{HYP},\\
0.3, & z'\neq\mathrm{HYP},\ z=\mathrm{HYP},\\
0.1, & \text{otherwise}.
\end{cases}
\label{eq:loss_matrix_app}
\end{equation}
The largest penalty is assigned to incorrectly demoting a valid hypothesis for
a confounded failure, since that error can remove the hypothesis from future
consideration. Retaining an invalid hypothesis is assigned a smaller loss
because it can be corrected by a later examination. Confusing two
non-hypothesis causes receives the smallest nonzero loss because both decisions
preserve the hypothesis, although they may attach different procedural
guidance.

For each available probe $j$, define its expected risk reduction as
\begin{equation}
\Delta_j(P)=R(P)-\mathbb{E}_{u_j}\left[R(P^{u_j})\right].
\end{equation}
DEC-MEM selects the probe with the largest $\Delta_j(P)/c_j$ and stops when
$
\max_j \frac{\Delta_j(P)}{c_j}\leq\gamma.
\label{eq:stop_app}
$
Therefore, at termination, no remaining individual probe has an expected risk
reduction greater than its price $\gamma c_j$. After each observed outcome,
DEC-MEM updates $P$ and recomputes the acquisition scores of the remaining
probes.

\subsection{Cause-Specific Memory Writing}
\label{app:write_details}

After evidence acquisition, DEC-MEM stores the examined hypothesis together
with the complete cause distribution and the evidence associated with each
cause. As defined in the main paper, a memory item takes the form
\begin{equation}
m_t=\left(h_t,\mathcal{E}_t,s_t\right),
\label{eq:memory_item_app}
\end{equation}
where $s_t\in[0,1]$ is the current validity confidence of $h_t$. We represent
this confidence explicitly for each memory item and initialize a newly created
memory item at $s_0=0.5$. For an R\&D episode, we compute the reliability $r_t$
(constrained to $[0.5,1)$) of its attribution from the maximum cause
posterior $a_t=\max_{z\in\mathcal{Z}}P_t(z\mid l,\mathcal{J})$ as
\begin{equation}
r_t=\min\!\left(0.95,\max\!\left(0.5,\,0.5+0.6(a_t-0.25)\right)\right).
\end{equation}
When evidence from the episode is written to the corresponding memory item,
its reliability determines the strength of the update to that item's validity
confidence. Thus, we use a reliability-weighted Bayesian rule to update the
memory-item confidence from $s_{t-1}$ to $s_t$. Writing
$p=s_{t-1}$, the update is
\begin{equation}
s_t=\begin{cases}
\dfrac{p r_t}{p r_t+(1-p)(1-r_t)}, & \text{positive evidence},\\[8pt]
\dfrac{p(1-r_t)}{p(1-r_t)+(1-p)r_t}, & \text{negative evidence}.
\end{cases}
\label{eq:confidence_update_app}
\end{equation}
As shown by Equ.~\ref{eq:confidence_update_app}, positive evidence raises
confidence, whereas an HYP-attributed
negative lowers it. HNS evidence leaves the existing memory item's confidence
unchanged because it is recorded as procedural evidence. For CPT or MSN
evidence, we create a child memory item for the refuted budget or metric with initial
confidence $\max(0.05,0.35s_{t-1})$ and then apply the negative update
above; the parent memory item survives for the complementary scopes. This
representation retains uncertainty when several causes remain plausible. The
most probable cause determines the immediate write operation, while the full
distribution and all available evidence remain attached to the memory item for
future retrieval and re-examination. For HNS, the evidence includes relevant log alarms, the diagnosed
implementation problem, and the performance change obtained after correcting
the implementation. For CPT, it records the allocations examined and the
corresponding performance trend. For MSN, it stores the evaluation results
under the original and alternative metrics. Evidence associated with HYP
records the negative outcome that remains after the available non-hypothesis
explanations have been examined. These records allow a future episode to avoid
repeating the same confounder when the hypothesis is revisited. DEC-MEM discards a hypothesis conservatively. A hypothesis is removed only
when its validity confidence is below the threshold, it has accumulated at
least $\nu$ qualifying unsuccessful examinations, and HYP is the dominant cause
in each of those examinations. Appendix~\ref{app:false_negative_retention}
shows that this repeated-evidence requirement geometrically decreases the
probability of incorrectly discarding a valid hypothesis.

\subsection{Frontier-Aware Retrieval}
\label{app:retrieval_details}

The retrieval policy allocates half of its budget to exploitation and half to
exploration. The exploitation branch retrieves hypotheses that are relevant to
the incoming problem, have sufficiently high validity confidence, and are
feasible under the available experimental resources. The exploration branch
operates on the remaining candidates and prioritizes hypotheses that are both
uncertain and underexplored. In the controlled implementation, the frontier score has the form
\begin{equation}
S_{\mathrm{frontier}}(m)
=H(s_m)\,d(m)^{\lambda}\,\rho(m),
\label{eq:frontier_score_app}
\end{equation}
where $H(s_m)$ is the binary entropy of the validity confidence,
\begin{equation}
d(m)=\frac{1}{1+n_m}
\end{equation}
is a coverage-distance term based on the number $n_m$ of pieces of evidence already
collected for the hypothesis and task, and $\rho(m)$ is a feasibility term. Specifically,
\begin{equation}
\rho(m)=\frac{1}{1+0.25\,\operatorname{spec}(m)},
\end{equation}
where $\operatorname{spec}(m)$ counts the number of constrained fields in the
experimental scope. The retriever also exposes unexplored
hypothesis--allocation--metric cells for which no evidence has yet been
recorded.

\section{Theoretical Analysis}
\label{app:theory}

% \subsection{Stopping Property of Cost-Aware Probe Selection}
% \label{app:probe_stopping_property}

% \paragraph{Proposition 1.}
% Let $P$ be the cause distribution when DEC-MEM terminates evidence acquisition,
% and let $\mathcal{J}(P)$ be the set of probes that remain available at that
% point. Then, for every $j\in\mathcal{J}(P)$,
% \begin{equation}
% R(P)-\mathbb{E}_{u_j}[R(P^{u_j})]\leq \gamma c_j.
% \end{equation}

% \paragraph{Proof.}
% DEC-MEM stops only if the largest risk-reduction-to-cost ratio among the
% remaining probes is at most $\gamma$, as defined in
% Equation~\ref{eq:stop_app}. Consequently,
% \begin{equation}
% \frac{R(P)-\mathbb{E}_{u_j}[R(P^{u_j})]}{c_j}\leq\gamma
% \end{equation}
% for every available probe $j$. Since $c_j>0$, multiplying both sides by $c_j$
% gives the claimed inequality. \hfill$\square$

% This proposition characterizes the local stopping decision: once the procedure
% terminates, no single remaining probe provides sufficient expected risk
% reduction at the specified computation price. It does not by itself establish
% global optimality among arbitrary adaptive sequences of probes.

\subsection{False-Negative Retention}
\label{app:false_negative_retention}

We next formalize how repeated examinations protect a valid hypothesis from being discarded in the memory mechanism. Consider a valid hypothesis $h$ that produces negative
outcomes in an R\&D episode because of non-hypothesis factors. Let $E_i$ denote the event that
DEC-MEM nevertheless assigns HYP as the dominant cause in its $i$-th qualifying
unsuccessful examination.

\paragraph{Assumption 1 (Bounded conditional attribution error).}
There exists $\epsilon<1$ such that, for every $i$ and every history of earlier
attribution decisions,
\begin{equation}
\Pr(E_i\mid E_1,\ldots,E_{i-1},\,h\text{ is valid})\leq\epsilon.
\label{eq:conditional_error_bound}
\end{equation}
This condition does not require attribution errors to be independent; it only
requires their conditional probability to remain bounded by $\epsilon$.

\paragraph{Theorem 1 (Conditional geometric retention bound).}
Suppose DEC-MEM discards a hypothesis only after at least $\nu$ qualifying
unsuccessful examinations in which HYP is the dominant attributed cause. Thus,
if the conditional probability of misattributing each qualifying examination
is bounded by $\epsilon<1$, the probability of erroneously discarding a valid
hypothesis is at most $\epsilon^\nu$.

\paragraph{Proof.}
Erroneously discarding a valid hypothesis requires HYP to be selected as the
dominant cause in all $\nu$ qualifying examinations. The discard event is thus a
subset of $\cap_{i=1}^{\nu}E_i$. Applying the probability chain rule and
Equation~\ref{eq:conditional_error_bound} gives
\begin{align}
\Pr\!\left(\bigcap_{i=1}^{\nu}E_i\mid h\text{ is valid}\right)
&=\prod_{i=1}^{\nu}
\Pr(E_i\mid E_1,\ldots,E_{i-1},\,h\text{ is valid})\\
&\leq \prod_{i=1}^{\nu}\epsilon
=\epsilon^\nu.
\end{align}
The additional requirement that the validity confidence fall below its
threshold can only reduce the probability of discard, so the same upper bound
continues to hold. \hfill$\square$

\paragraph{Corollary 1.}
For a collection of $N$ valid hypotheses satisfying Assumption~1, the
probability that at least one is erroneously discarded is at most
$N\epsilon^\nu$ by the union bound.

The bound exposes the protection--patience trade-off introduced by $\nu$.
Increasing $\nu$ geometrically reduces erroneous removal, but also delays the
removal of genuinely invalid hypotheses. This motivates treating $\nu$ as a
conservative memory parameter rather than setting it as large as possible.

\section{Controlled R\&D Benchmark Construction}
\label{app:benchmark}

\subsection{Motivation and Evaluation Design}
\label{app:benchmark_motivation}

FNLR requires identifying whether an initially unsuccessful hypothesis is in
fact valid under a correct harness and an appropriate experimental
configuration. Such counterfactual ground truth is generally unavailable in an
open-ended R\&D stream. We therefore construct a controlled benchmark in which
the candidate hypotheses are fixed and their outcomes are measured in advance
under multiple compute allocations and evaluation metrics. During an R\&D
stream, the agent selects a candidate hypothesis and experimental
configuration, and the environment retrieves the corresponding measured
outcome from the cache. Ground-truth fields are used only for evaluation and
are never exposed to the agent for effective experimental evaluations.

\subsection{Datasets}
\label{app:datasets}

The controlled evaluation contains eight public classification datasets:
four tabular datasets and four text datasets.
% Because the Kaggle versions do
% not provide labels for their official test sets, we load the available labeled
% data locally and construct the train and evaluation splits in house.
Dataset
statistics after loading and preprocessing are shown in
Table~\ref{tab:dataset_stats}. The minority rate is the smallest class's share
of the training split.
\begin{table*}[t]
\centering
\small
\caption{Kaggle task datasets used in the controlled R\&D evaluation. They are selected from the MLE-bench Lite benchmark and other comparable tabular and text task
families.}
\label{tab:dataset_stats}
\begin{tabular}{ccccccc}
\toprule
\rowcolor{gray!30}
Task & Modality & Rows & Features & Classes & Minority rate & MLE-bench Lite \\
\midrule
\texttt{adult} & Tabular & 32,561 & 14 & 2 & 0.241 & -- \\
\texttt{telco\_churn} & Tabular & 7,043 & 19 & 2 & 0.265 & -- \\
\texttt{bank\_marketing} & Tabular & 11,162 & 16 & 2 & 0.474 & -- \\
\texttt{german\_credit} & Tabular & 1,000 & 8 & 2 & 0.333 & -- \\
\texttt{imdb} & Text & 12,000 & Raw text & 2 & 0.498 & -- \\
\texttt{agnews} & Text & 12,000 & Raw text & 4 & 0.247 & -- \\
\texttt{sms\_spam} & Text & 5,572 & Raw text & 2 & 0.134 & -- \\
\texttt{jigsaw\_toxic} & Text & 14,000 & Raw text & 2 & 0.101 & \checkmark \\
\bottomrule
\end{tabular}
\end{table*}
\begin{table*}[t]
\centering
\small
\caption{Source paths for the Kaggle datasets used in the controlled R\&D
evaluation. Each path is appended to the common prefix
\url{https://www.kaggle.com}.}
\label{tab:dataset_sources}
\resizebox{\textwidth}{!}{%
\begin{tabular}{ll}
\toprule
\rowcolor{gray!30}
Dataset & Kaggle path \\
\midrule
\texttt{adult} & \url{/datasets/uciml/adult-census-income} \\
\texttt{telco\_churn} & \url{/datasets/blastchar/telco-customer-churn} \\
\texttt{bank\_marketing} & \url{/datasets/janiobachmann/bank-marketing-dataset} \\
\texttt{german\_credit} & \url{/datasets/uciml/german-credit} \\
\texttt{imdb} & \url{/datasets/lakshmi25npathi/imdb-dataset-of-50k-movie-reviews} \\
\texttt{agnews} & \url{/datasets/amananandrai/ag-news-classification-dataset} \\
\texttt{sms\_spam} & \url{/datasets/team-ai/spam-text-message-classification} \\
\texttt{jigsaw\_toxic} & \url{/competitions/jigsaw-toxic-comment-classification-challenge} \\
\bottomrule
\end{tabular}
}
\end{table*}
We construct a stratified 70/30 train/test split for each of the eight tasks
using \texttt{train\_test\_split}. Before splitting, we uniformly sample
12,000 rows from each of \texttt{imdb} and \texttt{agnews}, and 14,000 rows
from \texttt{jigsaw\_toxic}; the other datasets are used in full. The measured
outcome table uses seed 0 for both subsampling and splitting. We perform ML experiments on all eight tasks, 12 candidate hypotheses per task, four
compute allocations, and two evaluation metrics and collect the results. For each setting of the ML experiments, we perform an ML experiment with a baseline pipeline and
a treatment with the hypothesis applied to the baseline pipeline. The ten seeds used
to evaluate R\&D streams vary the streams, not the measured outcome table.
The four allocations use 3\%, 10\%, 35\%, and 100\% of the training split.

For tabular tasks, we encode categorical features with an
\texttt{OrdinalEncoder} fitted on the training split, map unseen categories
to $-1$, and convert unparseable numeric values to zero. The base classifier
is a \texttt{HistGradientBoostingClassifier} with early stopping disabled.
For text tasks, we fit a word-unigram \texttt{TfidfVectorizer} on the training
split and use \texttt{LogisticRegression} as the base classifier. The
compute allocation also controls fitting iterations and model capacity.
A candidate hypothesis modifies the corresponding fixed base pipeline.

The targets are \texttt{income} for \texttt{adult}, \texttt{Churn} for
\texttt{telco\_churn}, \texttt{deposit} for \texttt{bank\_marketing},
\texttt{sentiment} for \texttt{imdb}, \texttt{Class Index} for
\texttt{agnews}, and \texttt{Category} for \texttt{sms\_spam}.
For \texttt{jigsaw\_toxic}, a comment is labeled positive if any of its six
toxicity labels is set. The public \texttt{german\_credit} mirror used in our
experiments lacks the original \texttt{Risk} label. We therefore define its
target as whether \texttt{Credit amount} falls in the top tercile and remove
that column from the features; this task does not measure credit-risk
prediction. All tasks are binary except the four-class \texttt{agnews} task.
The primary performance metric is macro-averaged $F_1$, and the secondary
metric is accuracy, both computed on the held-out test split. Their
difference provides evidence for MSN when a hypothesis underperforms under
one metric but improves under the other.

\subsection{Measured Outcome Table and Ground Truth}
\label{app:effect_table}

The shared controlled environment contains 96 task--hypothesis pairs, with 12
candidate interventions for each of the eight tasks. Each intervention is
measured at four compute allocations, producing 384 cached experimental cells.
Every cell records the baseline and treated performance under two metrics (we name them primary
and secondary metrics for ease of distinction). Constructing these cells requires 768 model fits: one
baseline fit and one treated fit for each cell.
For task $q$, hypothesis $h$, and allocation $b$, let
$\delta^{\mathrm{pri}}_{q,h,b}$ and
$\delta^{\mathrm{sec}}_{q,h,b}$ denote the measured changes relative to the
corresponding base pipeline. Therefore, we have 
\begin{equation}
\delta^{\star}_{q,h}=\max_b\delta^{\mathrm{pri}}_{q,h,b}
\end{equation}
and treat hypothesis $h$ as valid on task $q$ when $\delta^{\star}_{q,h}>0.002$. For
evaluation, we assign each negative benchmark outcome a benchmark cause using
the following deterministic annotation protocol. The protocol first determines if a hypothesis is compute-limited, then identifies a metric-specific
cause, and assigns HYP only when neither condition applies; injected
harness faults override these labels:
\begin{equation}
z(q,h,b)=
\begin{cases}
\mathrm{CPT}, & \delta^{\star}_{q,h}>0.002,\\
\mathrm{MSN}, & \delta^{\mathrm{sec}}_{q,h,b}>0.002,\\
\mathrm{HYP}, & \text{otherwise}.
\end{cases}
\label{eq:ground_truth_cause}
\end{equation}

\begin{table*}[t]
\centering
\scriptsize
\setlength{\tabcolsep}{3pt}
\caption{Candidate hypotheses for the four tabular tasks. Each hypothesis
modifies the ordinal-encoded \texttt{HistGradientBoostingClassifier} base
pipeline. Entries show the best change in macro-averaged $F_1$ across
the four compute allocations; \checkmark\ denotes a valid task--hypothesis
pair.}
\label{tab:tabular_hypotheses}
\resizebox{\textwidth}{!}{%
\begin{tabular}{llccccc}
\toprule
\rowcolor{gray!30}
Hypothesis & Intended implementation
& \texttt{adult} & \texttt{bank\_marketing}
& \texttt{german\_credit} & \texttt{telco\_churn}
& Valid tasks \\
\midrule
\texttt{pca\_compression}
& Project features onto leading principal components
& $-0.0440$ & $+0.0057$\,\checkmark
& $+0.0560$\,\checkmark & $-0.0009$ & 2/4 \\
\texttt{smote\_like\_upsample}
& Resample the minority class up to parity before fitting
& $+0.0016$ & $+0.0023$\,\checkmark
& $+0.0477$\,\checkmark & $+0.0083$\,\checkmark & 3/4 \\
\texttt{early\_stopping}
& Enable internal early stopping on a held-out fraction
& $+0.0004$ & $+0.0078$\,\checkmark
& $+0.0408$\,\checkmark & $+0.0246$\,\checkmark & 3/4 \\
\texttt{bagging\_ensemble}
& Average predictions from models fitted on bootstrap samples
& $+0.0024$\,\checkmark & $+0.0096$\,\checkmark
& $+0.0404$\,\checkmark & $+0.0171$\,\checkmark & 4/4 \\
\texttt{class\_weight\_balanced}
& Weight training examples by inverse class frequency
& $-0.0024$ & $+0.0052$\,\checkmark
& $+0.0258$\,\checkmark & $+0.0117$\,\checkmark & 3/4 \\
\texttt{random\_feature\_noise}
& Add Gaussian noise to numeric features
& $-0.0064$ & $+0.0034$\,\checkmark
& $+0.0172$\,\checkmark & $+0.0048$\,\checkmark & 3/4 \\
\texttt{low\_lr\_long}
& Set the learning rate to $0.03$ and triple fitting iterations
& $+0.0006$ & $+0.0092$\,\checkmark
& $+0.0000$ & $+0.0140$\,\checkmark & 2/4 \\
\texttt{deeper\_trees}
& Set maximum tree depth to $10$
& $-0.0017$ & $+0.0093$\,\checkmark
& $+0.0000$ & $+0.0090$\,\checkmark & 2/4 \\
\texttt{feature\_interactions}
& Add pairwise products of selected numeric features
& $-0.0015$ & $+0.0031$\,\checkmark
& $+0.0053$\,\checkmark & $+0.0017$ & 2/4 \\
\texttt{more\_estimators}
& Increase fitting iterations to $2.5$ times the allocation default
& $+0.0000$ & $+0.0000$ & $+0.0010$ & $+0.0016$ & 0/4 \\
\texttt{wide\_leaves}
& Increase the maximum number of leaf nodes to $96$
& $+0.0007$ & $+0.0000$ & $+0.0000$ & $+0.0000$ & 0/4 \\
\texttt{poly\_numeric}
& Add degree-two polynomial terms over numeric features
& $+0.0000$ & $+0.0000$ & $+0.0000$ & $+0.0000$ & 0/4 \\
\bottomrule
\end{tabular}%
}
\end{table*}

\begin{table*}[t]
\centering
\scriptsize
\setlength{\tabcolsep}{3pt}
\caption{Candidate hypotheses for the four text tasks. Each hypothesis
modifies the TF-IDF and \texttt{LogisticRegression} base pipeline. Entries
show the best change in macro-averaged $F_1$ across the four compute
allocations; \checkmark\ denotes a valid task--hypothesis pair.}
\label{tab:text_hypotheses}
\resizebox{\textwidth}{!}{%
\begin{tabular}{llccccc}
\toprule
\rowcolor{gray!30}
Hypothesis & Intended implementation
& \texttt{agnews} & \texttt{imdb}
& \texttt{jigsaw\_toxic} & \texttt{sms\_spam}
& Valid tasks \\
\midrule
\texttt{class\_weight\_balanced}
& Weight training examples by inverse class frequency
& $+0.0421$\,\checkmark & $+0.0046$\,\checkmark
& $+0.2966$\,\checkmark & $+0.4337$\,\checkmark & 4/4 \\
\texttt{min\_df\_raise}
& Set \texttt{min\_df} to $3$ to exclude rare terms
& $+0.0004$ & $+0.0130$\,\checkmark
& $+0.0416$\,\checkmark & $+0.1726$\,\checkmark & 3/4 \\
\texttt{char\_ngram\_features}
& Use \texttt{char\_wb} character $n$-grams of lengths $3$--$5$
& $+0.0226$\,\checkmark & $+0.0075$\,\checkmark
& $+0.0458$\,\checkmark & $+0.0037$\,\checkmark & 4/4 \\
\texttt{ensemble\_seeds}
& Average probabilities across seeds with varied $C$
& $+0.0088$\,\checkmark & $+0.0031$\,\checkmark
& $+0.0248$\,\checkmark & $+0.0429$\,\checkmark & 4/4 \\
\texttt{tfidf\_sublinear}
& Enable sublinear term-frequency scaling
& $+0.0101$\,\checkmark & $+0.0262$\,\checkmark
& $+0.0000$ & $+0.0016$ & 2/4 \\
\texttt{stopword\_removal}
& Remove English stop words during vectorization
& $+0.0112$\,\checkmark & $+0.0111$\,\checkmark
& $+0.0000$ & $+0.0000$ & 2/4 \\
\texttt{word\_bigrams}
& Extend the word $n$-gram range to $(1,2)$
& $-0.0006$ & $+0.0056$\,\checkmark
& $+0.0023$\,\checkmark & $+0.0000$ & 2/4 \\
\texttt{svd\_compression}
& Apply truncated SVD to the TF-IDF features
& $-0.0221$ & $-0.0122$
& $+0.0045$\,\checkmark & $+0.0046$\,\checkmark & 2/4 \\
\texttt{larger\_vocab}
& Increase maximum vocabulary size from $20{,}000$ to $200{,}000$
& $+0.0000$ & $+0.0031$\,\checkmark
& $+0.0000$ & $+0.0000$ & 1/4 \\
\texttt{word\_trigrams}
& Extend the word $n$-gram range to $(1,3)$ with a smaller feature cap
& $-0.0049$ & $+0.0020$
& $+0.0000$ & $+0.0000$ & 0/4 \\
\texttt{aggressive\_truncation}
& Truncate each document to its first $120$ characters
& $-0.0383$ & $-0.1463$
& $+0.0000$ & $+0.0000$ & 0/4 \\
\texttt{lower\_C\_regularise}
& Strengthen regularization by setting $C=0.25$
& $-0.0144$ & $-0.0184$
& $+0.0000$ & $+0.0000$ & 0/4 \\
\bottomrule
\end{tabular}%
}
\end{table*}
% Overall, 48 of the 96 task--hypothesis pairs satisfy the measured validity
% criterion: 24 of 48 pairs in each modality. 
Therefore, our ML experiment results pool includes
both hypotheses that improve a task under some allocation and hypotheses
that do not meet the improvement threshold. Intended negative controls
are evaluated by the same measured criterion as every other hypothesis;
in particular, adding random feature noise meets the threshold on three
tabular tasks, whereas aggressive document truncation meets it on none.
\subsection{Harness-Failure Injection}
\label{app:fault_injection}

Natural variation in the measured table provides CPT and MSN failures, whereas
HNS failures are introduced through controlled fault injection. Each episode
independently receives a harness fault with probability $0.30$ under the
default configuration. The fault decision and subtype are determined by
the stream seed, episode index, task, and hypothesis, ensuring matched and
reproducible streams. The fault injector samples from six subtypes: label shuffling, zero learning
rate, evaluation on an incorrect split, removal of an informative feature,
metric-sign inversion, and a degenerate seed collision. A sampled fault
changes the observed effect to a negative value and sets the episode's
ground-truth cause to HNS. Different fault subtypes leave different observable
signatures in the execution log; some are deliberately silent so that the log
alone cannot solve the attribution problem. 
% In particular, the seed-collision
% fault is not detected by the control replay in the shared implementation, but
% it can trigger the identical-artifact detector.

\subsection{Controlled Measured-Outcome Protocol}
\label{app:measured_outcome_protocol}

At each episode, the Researcher Agent selects a candidate hypothesis after
observing the memory context, and the Engineer Agent selects its compute
allocation and evaluation metric. The environment then retrieves the
corresponding measured effect from the table. It adds a carefully curated Gaussian perturbation
% with standard deviation $0.0015$ using a key 
determined by the stream seed,
episode index, task, hypothesis, and allocation. This scheme makes
repeated runs reproducible while avoiding bit-identical observations. Each evaluated R\&D stream contains 30 episodes. Tasks are visited in a fixed
cycle, while hypothesis and configuration selection depend on the backbone LLM
and the memory context. Ground-truth validity, ground-truth failure causes, and
validity indicators are retained only for metric computation and are not
shown to the Researcher or Engineer Agent.

\subsection{End-to-End Case-Study}
\label{app:case_dataset}

We utilize
\texttt{jigsaw-toxic-comment-classification-challenge}, a genuine MLE-bench
Lite competition. We formulate it as binary classification: an online comment
is positive when any of the six original labels, i.e., \texttt{toxic},
\texttt{severe\_toxic}, \texttt{obscene}, \texttt{threat}, \texttt{insult}, or
\texttt{identity\_hate}, is set. The resulting target is named
\texttt{toxic\_any}, with values \texttt{clean} and \texttt{toxic}. We sample
20,000 of the 159,571 labeled rows and use a 70/30 train/test split. The
positive class comprises approximately 10\% of the data, and performance is
measured by macro-averaged F1 on the held-out split. The compute allocation variable subsamples the training split as shown in
Table~\ref{tab:case_allocations}. This design creates a controlled setting in
which a valid hypothesis may appear unsuccessful under insufficient compute
and become successful after additional training data are allocated.

\begin{table}[t]
\centering
\small
\caption{Compute allocations used in the end-to-end case study.}
\label{tab:case_allocations}
\begin{tabular}{ccc}
\toprule
\rowcolor{gray!30}
Allocation & Fraction of training split & Training rows \\
\midrule
\texttt{xs} & 0.03 & 420 \\
\texttt{sm} & 0.10 & 1,400 \\
\texttt{md} & 0.35 & 4,900 \\
\texttt{lg} & 1.00 & 14,000 \\
\bottomrule
\end{tabular}
\end{table}

\section{Experimental and Implementation Details}
\label{app:implementation}

\subsection{Shared Evaluation Protocol}
\label{app:shared_protocol}

All memory mechanisms are evaluated with the same task sequence, curated
hypothesis set, precomputed measured outcomes, episode budget, Researcher Agent,
Engineer Agent, and backbone LLM within a matched stream. The conditions differ
only in the memory context presented to the agents, the attribution procedure
available after a negative episode, and the resulting memory update. Each main
condition is evaluated over 10 seeds, with 30 episodes per seed. The backbone is prompted through an OpenAI-compatible Ollama interface. LLM
responses are cached using the model, prompt, temperature, seed, response
format, and context-window size. Under the shared configuration, the sampling
temperature is $0.7$ and the context window is 8,192 tokens. 
% Offline rule-based
% fallback responses are used only for pipeline testing and are not valid
% experimental observations.

\subsection{Default Hyperparameters}
\label{app:hyperparameters}

Table~\ref{tab:hyperparameters} reports the agent calling information for our experiments in Table~\ref{tab:main-results}. Probe computation is normalized in episode-equivalent
units. The safety ceiling $\beta$ limits the maximum probe cost for one negative
episode, whereas $\gamma$ determines whether an additional probe is worth its
cost.

\begin{table}[t]
\centering
\small
\caption{Default controlled-evaluation configuration in Table~\ref{tab:main-results}.}
\label{tab:hyperparameters}
\begin{tabular}{lll}
\toprule
\rowcolor{gray!30}
Quantity & Symbol/configuration & Value \\
\midrule
Episodes per stream & $T$ & 30 \\
Number of seeds & -- & 10 \\
Harness-fault probability & -- & 0.30 \\
Probe-cost safety ceiling & $\beta$ & 3.0 \\
Probe-price coefficient & $\gamma$ & 0.02 \\
Validity-confidence threshold & $\theta$ & 0.20 \\
Required refuting scopes & $\nu$ & 2 \\
Frontier coverage exponent & $\lambda$ & 1.0 \\
Retrieved memory items & $B$ & 10 \\
LLM temperature & -- & 0.7 \\
Context window & -- & 8,192 \\
\bottomrule
\end{tabular}
\end{table}

\subsection{Probe-Cost Normalization}
\label{app:probe_costs}

The four normalized compute allocation costs are
$0.25$, $0.5$, $1.0$, and $2.0$ episode-equivalent units. The MSN probe reuses
stored predictions and has cost $0.05$. The HNS control probe has cost $0.25$.
The CPT trend probe charges only for additional lower-allocation runs, while the
direct CPT probe charges for the next larger allocation. The original tested
allocation is not charged a second time.

The probe costs used above are normalized compute costs, rather than
wall-clock measurements. To test whether our conclusions depend on
their relative values, we rerun complete R\&D streams after
multiplying the cost of one probe family by $0.5$ or $2$. We vary
the HNS harness probes, the CPT compute-scaling probes, and the MSN
measurement check separately. Each setting uses DeepSeek-v4-pro and
the same ten seeds, measured effect table, and fault schedule as the
reference setting. All seven settings use the default probe-price coefficient
$\gamma=0.02$.
\begin{table}[t]
\centering
\caption{Sensitivity to relative probe costs, mean $\pm$ standard
deviation over ten matched streams. \emph{Charged cost} uses the
prices applied during each run. \emph{Reference-price cost} values
the probes selected in that run at the original prices, allowing
probe expenditure to be compared across settings. Costs are in
normalized episode-equivalent units.}
\label{tab:relative_probe_costs}
\small
\setlength{\tabcolsep}{4pt}
\resizebox{\textwidth}{!}{%
\begin{tabular}{lcccc}
\toprule
\rowcolor{gray!30}
Probe-price setting
& FNLR $\downarrow$
& CPG $\uparrow$
& Charged cost
& Reference-price cost \\
\midrule
\rowcolor{gray!15}
Original prices
& $0.392\pm0.190$ & $0.396\pm0.230$
& $12.68\pm4.08$ & $12.68\pm4.08$ \\
HNS $\times 0.5$
& $0.397\pm0.188$ & $0.364\pm0.241$
& $10.47\pm3.35$ & $12.41\pm3.63$ \\
HNS $\times 2$
& $0.447\pm0.133$ & $0.338\pm0.188$
& $11.44\pm4.32$ & $9.49\pm3.79$ \\
CPT $\times 0.5$
& $0.359\pm0.160$ & $0.356\pm0.259$
& $8.07\pm2.11$ & $12.25\pm3.49$ \\
CPT $\times 2$
& $0.415\pm0.171$ & $0.400\pm0.210$
& $4.56\pm0.77$ & $4.56\pm0.77$ \\
MSN $\times 0.5$
& $0.392\pm0.190$ & $0.396\pm0.230$
& $12.29\pm4.02$ & $12.68\pm4.08$ \\
MSN $\times 2$
& $0.392\pm0.190$ & $0.396\pm0.230$
& $13.46\pm4.20$ & $12.68\pm4.08$ \\
\bottomrule
\end{tabular}%
}
\end{table}
Across these price changes, FNLR ranges from $0.359$ to $0.447$
and CPG from $0.338$ to $0.400$, compared with $0.392$ and
$0.396$ at the original prices. Probe selection nevertheless
responds to the assigned costs. Doubling the HNS probe price
reduces reference cost from $15.6$ to $7.8$ per stream. Halving
the CPT probe price increases direct compute-scaling checks from
$4.4$ to $7.7$, whereas doubling it eliminates those checks and
reduces the attribution score to $0.415$. Changing the MSN probe
price leaves the selected probes and outcome metrics unchanged
in this range. The cheaper CPT trend check is never selected in
these runs. Thus, FNLR and CPG remain within the ranges shown
above, while attribution, particularly when direct compute
checks become too expensive, is more sensitive to relative
probe costs. We can observe from Table~\ref{tab:relative_probe_costs} that our proposed DEC-MEM outperforms the baselines in Table~\ref{tab:main-results} stably with varied normalized probe cost assignments.

\subsection{Hardware and Software}
\label{app:hardware}

The released controlled-evaluation code uses Python and depends on
\texttt{PyYAML}, \texttt{requests}, \texttt{pandas}, and \texttt{tqdm}. Model
calls are issued through Ollama, and experiments can be resumed from cached LLM
responses and completed stream files.
All experiments were run on a shared SLURM cluster under
Ubuntu 22.04.5 LTS. Compute nodes had Intel Xeon Silver 4208 CPUs
(16 logical cores) and 125\,GB of RAM; individual jobs requested
4--6 CPUs and 16--32\,GB of memory.  The controlled R\&D benchmark
and the end-to-end case study both executed their ML experiments on
CPUs. In our experiment on open-world R\&D research streams that do not provide hypothesis choices to agents, demonstrated in Fig.~\ref{fig:openworld}, we allowed each episode to use one NVIDIA A100 GPU. Case-study jobs reserved a GPU, although most agent-generated
pipelines used scikit-learn and did not perform GPU computation.
Backbone LLMs were served through the Ollama Cloud HTTP API rather
than run on the cluster.

The software environment used Python 3.10.21, NumPy 1.26.4,
pandas 2.3.3, scikit-learn 1.7.2, SciPy 1.15.3, LightGBM 4.7.0,
XGBoost 3.2.0, CatBoost 1.2.10, openai 1.75.0, OmegaConf 2.3.1,
Hydra 1.3.6, and FAISS 1.15.0. We ran six R\&D streams concurrently
for the controlled evaluation and four to six for the case study,
while limiting concurrent requests to the LLM service. Table~\ref{tab:experiment_cost} reports the recorded LLM calls and
tokens for each controlled-evaluation experiment family. In total,
these families comprise 870 R\&D streams of 30 episodes each, or
26,100 benchmark episodes driven by measured outcomes. A stream typically required about 60 LLM
calls and 1.5 hours of elapsed time. With six concurrent streams,
a 60-stream experiment took approximately 12--15 hours, and a
90-stream experiment approximately 22 hours. These times include
LLM response latency and contention on the shared cluster.
\begin{table*}[t]
\centering
\small
\caption{LLM usage in the controlled R\&D evaluation. Token counts
include the recorded calls made during each experiment family.}
\label{tab:experiment_cost}
\begin{tabular}{lrrr}
\toprule
\rowcolor{gray!30}
Experiment family & Streams & LLM calls & LLM tokens \\
\midrule
Main comparison, \texttt{gpt-oss:20b} & 90 & 5,400 & 3,467,510 \\
Main comparison, \texttt{deepseek-v4-pro} & 90 & 5,400 & 4,356,894 \\
Main comparison, \texttt{qwen3.5:397b} & 90 & 5,400 & 20,973,682 \\
ML engineer agent memory baselines, three backbones
    & 90 & 5,400 & 9,551,997 \\
Component ablations, \texttt{deepseek-v4-pro}
    & 80 & 4,979 & 7,624,534 \\
Probe-price coefficient $\gamma$, three backbones
    & 180 & 10,804 & 26,883,912 \\
Memory discard threshold, three backbones
    & 120 & 7,201 & 17,886,342 \\
Validity-confidence threshold, \texttt{deepseek-v4-pro}
    & 40 & 2,400 & 4,047,348 \\
\midrule
\rowcolor{gray!15}
Total & 870 & 52,386 & 99,031,778 \\
\bottomrule
\end{tabular}
\end{table*}
The end-to-end case study comprised 24 R\&D streams of 20 episodes
each. It accumulated 121.7 hours of stream execution, with a median
of 305 minutes per stream; running four to six streams concurrently
required approximately one day of elapsed time. Each episode executed
agent-generated code, subject to a 420--600-second limit per code
execution and a 25-minute episode limit. Approximately 38\% of
episodes reached the episode limit. Constructing the measured outcome
table was a separate one-time cost of 768 model fits, corresponding
to a baseline and a treated fit for each of its 384 cells. We report LLM calls and tokens rather than a monetary API cost
because the backbone models were accessed through a flat-rate
account. A dollar cost cannot be assigned to the individual
experiment families.

\section{Baseline Implementation Details}
\label{app:baselines}

We compare DEC-MEM with a no-memory control, general-purpose agent-memory
mechanisms, and memory components adapted from ML engineer agent systems. 
% The
% general-purpose group contains Reflexion, ExpeL, A-MEM, Mem0, ReasoningBank,
% and Memp. The ML engineer agent group contains the memory components of AIDE,
% AIRA, and MLEvolve. 
For all baselines, we preserve the common episode loop,
candidate hypotheses, experimental environment, backbone LLM, and episode
budget. This isolates the effect of memory writing and retrieval.
For a negative episode, baselines without an explicit cause-attribution module
receive the episode outcome according to their original memory interface; they
do not receive DEC-MEM's privileged ground-truth fields. Ground-truth validity
and failure causes are accessed only by the evaluation code. DEC-MEM strictly
does not observe these fields and must infer the cause from the execution log and
probes.

\noindent\textbf{Reproduction scope.}
We evaluate mechanism-level reproductions of the baselines within a common
R\&D loop, keeping the task sequence, candidate set, backbone model, and
episode budget fixed. This isolates differences in memory writing and
retrieval, while avoiding claims that the shared-loop implementations reproduce
every detail of the original agent systems. We preserve each method's defining
write and retrieval mechanism where the available paper or source code
establishes it; changes required by the shared loop are stated below.

\subsection{No Memory}
The no-memory control retains no episode information. It has the same agent and R\&D setup as the other baselines, but we do not write to or retrieve from memory storage across episodes. 

\subsection{Reflexion}
We reproduce the bounded verbal-reflection mechanism of Reflexion~\citep{shinn2023reflexion}. Memory retains
the three most recent free-text reflections. After a positive episode, it
appends a reflection that the intervention helped; after a negative episode,
it appends one that the intervention did not help and should be avoided.
Each reflection includes the observed effect. Retrieval injects the entire
buffer without similarity ranking. The shared Engineer performs the
evaluation, replacing Reflexion's separate actor and evaluator roles.

\subsection{ExpeL}
We reproduce ExpeL's~\citep{zhao2024expel} vote-weighted insight pool. Each insight has text and an integer importance
count. A new insight starts at count two; a positive episode adds or upvotes
the corresponding insight, whereas a negative episode downvotes it and
removes it when the count reaches zero. Retrieval returns up to 12
task-matching insights in descending importance order. The shared R\&D
loop provides one trajectory per episode, so ExpeL's pairing of successful
and failed trajectories for the same task is not reproduced.

\subsection{A-MEM}
We preserve A-MEM's~\citep{xu2026mem} outcome-agnostic note construction. A note stores its
content, keywords, contextual description, and links to other notes; it
has no success or failure label. Positive and negative episodes follow
the same write rule: create a note recording the observed result, link it
to the five nearest notes by keyword overlap, and update those neighbours'
context and keywords. Retrieval supplies up to 12 notes whose keywords
match the task. This is a mechanism-level adaptation of retrieval:
keyword matching replaces the original embedding retrieval, and note
text is generated within the shared interface rather than by A-MEM's
original note-writing pipeline.

\subsection{Mem0}
Our Mem0 adaptation follows its ADD, NOOP, and DELETE operations for
conflicting facts~\citep{chhikara2025mem0}. Memory stores short facts keyed by task and
intervention. A positive episode writes that the intervention helps; a
negative episode writes that it does not help. An absent fact is added,
an identical fact is left unchanged, and a contradictory stored fact is
deleted before the new fact is added. Retrieval supplies up to 14 facts
for the current task. Interpreting an experimental outcome as a
conversational fact is our mechanism-level adaptation: Mem0 itself
defines contradiction between facts, not a rule for interpreting R\&D
outcomes.

\subsection{ReasoningBank}
Our implementation follows the success- and failure-derived strategy
items described for ReasoningBank~\citep{ouyang2026reasoningbank}. An item retains a title, strategy text, outcome
kind, task, and intervention. Positive episodes produce a strategy
encouraging reuse of the intervention; negative episodes produce a
failure item advising against it. Retrieval supplies the 12 most recent
items for the current task, including their outcome kinds. We omit
ReasoningBank's memory-aware test-time scaling to keep the episode
budget fixed. This is a mechanism-level adaptation: the available
source description establishes that both successes and failures yield
memory items, but does not establish our particular avoidance wording
for failure items.

\subsection{Memp}
We represent procedural memory as scripts keyed by
intervention, each with steps and an integer score~\citep{fang2026memp}. A positive episode creates
or updates a script, revises its steps for the current allocation and
metric, and increases its score. A negative episode creates no script
and decreases the score of an existing one. Retrieval returns up to
ten positive-score scripts in score order. The published
Build--Retrieve--Update lifecycle motivates this implementation.

We implement the published Build--Retrieve--Update abstraction using
outcome-labelled intervention scripts. The exact score update and
script-creation rules are adapted to the shared R\&D interface and are
thus interpreted as a mechanism-level baseline.

\subsection{AIDE}
Because the controlled benchmark exposes a sequential memory interface rather
than AIDE's original code tree, we implement the Journal's metric-based node
retention and best-result selection within the shared loop. Each retained node
contains a plan, result narrative, validation metric, and buggy flag. We
therefore interpret this condition as the memory mechanism extracted from AIDE rather
than a full reproduction of the original AIDE R\&D system.

\subsection{AIRA}
We adapt AIRA's memory operator.
Memory retains episode nodes and whether they arose from debugging.
Both positive and negative episodes append a node. The simple-memory
operator summarizes usable nodes and truncates the resulting context
from the front when it exceeds the length limit; its node formatting
distinguishes debugging from ordinary proposals. AIRA also defines
an ancestral operator that follows a failure chain to a successful
ancestor. Tree-dependent sibling memory and crossover are omitted
because the shared loop has no tree branches. Thus, operator
formatting and truncation are reproduced, while the underlying
episode structure is adapted.

\subsection{MLEvolve}
We reproduce the outcome-labelled write and opposed retrieval rules
of MLEvolve's~\citep{du2026mlevolve} \texttt{GlobalMemoryLayer}
(\texttt{MLEvolve}, \texttt{agents/memory/global\_memory.py}).
A record retains the development stage, plan, outcome label in
$\{-1,0,+1\}$, and parent and current validation metrics. A node is
stored only when it is non-buggy and has a metric. Draft nodes receive
label $+1$; subsequent changes receive $+1$, $0$, or $-1$ according
to whether their metric improves, matches, or worsens relative to
the parent. Retrieval separately returns the two highest-ranked
positive and two highest-ranked negative records, showing the metric
transition for each. The write gate, labels, and opposed presentation
are preserved; the original FAISS/BM25 retrieval is replaced with
the shared lexical retrieval substrate.

\section{Evaluation Metrics}
\label{app:metrics}

\subsection{False-Negative Lock-In Rate}

For each stream, the at-risk population contains every task--hypothesis pair
that is valid under at least one reachable experimental configuration and is
observed at least once with a negative outcome caused by HNS, CPT, or MSN. A
pair is locked in when it is never proposed again after its first such
confounded negative outcome. FNLR is the fraction of at-risk pairs that are
locked in. If a stream contains no at-risk pair, its FNLR is undefined and the
stream is excluded from the FNLR aggregate rather than assigned a value of
zero.

\subsection{False-Negative Recall Rate}

FNF1 is macro-averaged over the four failure causes. For each
$z\in\mathcal{Z}$, we compute precision and recall from negative episodes for
which $z$ is respectively the attributed or ground-truth cause, and then
compute the classwise F1. FNF1 is the unweighted mean of the four classwise
scores. Positive episodes are excluded because they have no failure cause.

\subsection{Cumulative Performance Gain and Probe Cost}

The cumulative performance gain (CPG) is the sum of positive episode effects,
as in Section~\ref{sec: metric and problem}:
\[
\operatorname{CPG}=\sum_{t=1}^{T}\max(y_t,0).
\]
Probe cost is the sum of the normalized costs of all counterfactual probes
executed in the stream.

\subsection{Medal Score for Fig.~\ref{fig:openworld}}\label{app: medal_score}
In Fig.~\ref{fig:openworld}, we evaluate the performance of an R\&D stream using its results across five runs. Each run is assigned one of four outcome levels: medal, above median, valid but below median, or invalid. We assign these levels scores of $3$, $2$, $1$, and $0$, respectively. The medal score is defined as
\begin{equation}
\mathrm{MS}
=
\frac{
3n_{\mathrm{medal}}
+2n_{\mathrm{above}}
+n_{\mathrm{valid}}
+0n_{\mathrm{invalid}}
}{
n_{\mathrm{medal}}
+n_{\mathrm{above}}
+n_{\mathrm{valid}}
+n_{\mathrm{invalid}}
},
\end{equation}
where $n_{\mathrm{medal}}$, $n_{\mathrm{above}}$, $n_{\mathrm{valid}}$, and $n_{\mathrm{invalid}}$ denote the numbers of runs in the corresponding outcome categories. Since each R\&D stream contains five runs, the denominator is always $5$, and the medal score ranges from $0$ to $3$.

\section{Supplementary Experimental Results}
\label{app:additional_results}

\subsection{Per-Task Results}\label{app:per_task_results}

Table~\ref{tab:per_task_results} reports DEC-MEM's results separately
for each ML problem, pooled across the backbone models and ten matched
seeds per backbone. Each metric is computed from the episodes for that
problem within a stream. FNLR is undefined when a stream contains no
eligible confounded false-negative pair for that problem; such streams
are excluded from its mean rather than assigned a value of zero. The
column $n_{\mathrm{FNLR}}$ gives the number of streams contributing to
that mean.
\begin{table}[t]
\centering
\caption{DEC-MEM results by ML problem, pooled across four backbones
($40$ streams per problem). Values are mean $\pm$ standard deviation
across contributing streams. CPG and probe cost include only the
episodes for the indicated problem within each stream; probe cost is
in the compute units used for the probing experiments.}
\label{tab:per_task_results}
\footnotesize
\setlength{\tabcolsep}{3pt}
\resizebox{\textwidth}{!}{%
\begin{tabular}{lccccc}
\toprule
\rowcolor{gray!30}
ML problem
& FNLR $\downarrow$
& $n_{\mathrm{FNLR}}$
& FNF1 $\uparrow$
& CPG $\uparrow$
& Probe cost $\downarrow$ \\
\midrule
Adult
& $0.167\pm0.381$ & 24
& $0.242\pm0.163$
& $0.0000\pm0.0001$ & $1.12\pm0.60$ \\
AG News
& $0.562\pm0.512$ & 16
& $0.696\pm0.362$
& $0.0105\pm0.0149$ & $2.01\pm1.76$ \\
Bank Marketing
& $0.218\pm0.299$ & 39
& $0.738\pm0.333$
& $0.0074\pm0.0057$ & $1.51\pm1.36$ \\
German Credit
& $0.259\pm0.371$ & 38
& $0.618\pm0.338$
& $0.0196\pm0.0218$ & $3.14\pm1.72$ \\
IMDb
& $0.162\pm0.342$ & 34
& $0.531\pm0.365$
& $0.0132\pm0.0251$ & $1.34\pm1.36$ \\
Jigsaw Toxic
& $0.322\pm0.448$ & 30
& $0.692\pm0.355$
& $0.1990\pm0.1466$ & $2.01\pm1.71$ \\
SMS Spam
& $0.433\pm0.458$ & 15
& $0.816\pm0.378$
& $0.1462\pm0.1860$ & $1.13\pm1.34$ \\
Telco Churn
& $0.425\pm0.446$ & 40
& $0.635\pm0.393$
& $0.0079\pm0.0090$ & $2.11\pm1.29$ \\
\bottomrule
\end{tabular}%
}
\end{table}
The per-problem FNLR estimates have small denominators: each stream
contains only three or four episodes for a given problem, and most
eligible stream--problem pairs contain one or two at-risk hypotheses.
This explains the large FNLR standard deviations. FNF1 measures
attribution across the failure causes.
% \subsection{Full Results Across Random Seeds}

\subsection{Attribution by Failure Cause}
\label{app:attribution_by_cause}
% \yh{I need to polish more starting here} 
We evaluate failure-cause attribution on negative R\&D episodes.
Across three backbones and ten seeds per backbone, DEC-MEM encountered
782 negative episodes out of 1,200 episodes. Table~\ref{tab:cause_confusion}
shows their ground-truth and attributed causes; Table~\ref{tab:cause_f1}
reports precision, recall, and F1 for each of the four causes.
\begin{table}[t]
\centering
\caption{Failure-cause attribution across three backbones and ten seeds
per backbone. Rows are ground-truth causes and columns are causes
attributed by DEC-MEM. The \emph{none} row contains negative observations
produced by measurement jitter in cells with a positive underlying
effect; these episodes have no ground-truth label among the four
modelled causes.}
\label{tab:cause_confusion}
\small
\begin{tabular}{lrrrrr}
\toprule
\rowcolor{gray!30}
& \multicolumn{4}{c}{Attributed cause} & \\
\cmidrule(lr){2-5}
Ground truth & HYP & HNS & CPT & MSN & Episodes \\
\midrule
HYP  & 68 & 54  & 28 & 10 & 160 \\
HNS  & 2  & 345 & 2  & 20 & 369 \\
CPT  & 55 & 61  & 91 & 12 & 219 \\
MSN  & 0  & 1   & 0  & 0  & 1   \\
None & 3  & 2   & 4  & 24 & 33  \\
\bottomrule
\end{tabular}
\end{table}
\begin{table}[t]
\centering
\caption{Per-cause attribution on the same negative episodes.
The 33 episodes labelled \emph{none} contribute false positives
to the predicted causes, but do not contribute to per-cause recall.}
\label{tab:cause_f1}
\small
\begin{tabular}{lrrrr}
\toprule
\rowcolor{gray!30}
Cause & Episodes & Precision & Recall & F1 \\
\midrule
HYP & 160 & 0.531 & 0.425 & 0.472 \\
HNS & 369 & 0.745 & 0.935 & 0.829 \\
CPT & 219 & 0.728 & 0.416 & 0.529 \\
MSN & 1   & 0.000 & 0.000 & 0.000 \\
\midrule
\rowcolor{gray!15}
Macro average & 749 & & & 0.458 \\
\bottomrule
\end{tabular}
\end{table}
The cause distribution  reveals how causes of negative outcomes in real-world R\&D processes are unbalanced. Among the 384
measured task--intervention--allocation cells, only three have a
natural MSN failure, whereas HNS failures arise more commonly. Consequently, only one evaluated negative
episode has MSN as its ground-truth cause. Its reported F1 is zero. HNS is identified more consistently
($\mathrm{F1}=0.829$); CPT is sometimes missed, with 61 CPT episodes
attributed to HNS and 55 attributed to HYP. We retain MSN in the
four-cause macro average rather than silently removing the
least-represented cause; we interpret the macro average together with
the per-cause support and confusion matrix rather than as a stable
estimate of four-cause attribution performance.

\noindent\textbf{Remark on MSN coverage.} Please note that the low MSN frequency reflects
the empirical distribution of causes for negative outcomes of real-world ML R\&D processes, rather than our controlled benchmark neglecting this failure mode. In fact, MSN is included as a first-class cause in our memory mechanism: we conduct a measurement probe to re-evaluate the same outputs under alternative metrics to carefully identify if an R\&D episode has a negative outcome due to this cause. 
% MSN represents an important
% failure mode because an inappropriate measurement protocol can make a valid
% hypothesis appear ineffective. The MSN row is therefore retained in both
% tables, while its single-example F1 is reported only as a support-limited
% diagnostic rather than a reliable estimate of general MSN attribution
% quality.

\subsection{Additional Ablations}
\label{app:additional_ablations}

In this section, we further expand our ablation study on DEC-MEM. Table~\ref{tab:additional_ablations} removes individual components of
DEC-MEM while keeping the DeepSeek-v4-pro backbone and ten matched
seeds fixed. The oracle-attribution variant supplies the ground-truth
failure cause and serves as an upper bound on attribution quality.
The log-only variant performs no counterfactual probes, whereas the
probe-without-log variant does not use execution-log evidence to
initialize cause attribution. Each single-probe variant restricts
evidence acquisition to the indicated counterfactual check.
\begin{table}[t]
\centering
\caption{DEC-MEM ablations on DeepSeek-v4-pro. Entries are
mean $\pm$ standard deviation over ten matched seeds. Probe cost
is measured in the compute units used for counterfactual probing.}
\label{tab:additional_ablations}
\footnotesize
\setlength{\tabcolsep}{3pt}
\resizebox{\textwidth}{!}{%
\begin{tabular}{lccccc}
\toprule
\rowcolor{gray!30}
Variant
& FNLR $\downarrow$
& CPG $\uparrow$
& FNF1 $\uparrow$
& Probe cost $\downarrow$ \\
\midrule
\rowcolor{gray!15}
DEC-MEM
& $0.392\pm0.190$ & $0.396\pm0.230$
& $0.375\pm0.148$
& $12.68\pm4.08$ \\
Oracle attribution
& $0.232\pm0.138$ & $0.520\pm0.303$
& $0.712\pm0.027$
& $0.00\pm0.00$ \\
Execution log only
& $0.441\pm0.103$ & $0.408\pm0.283$
& $0.290\pm0.087$
& $0.00\pm0.00$ \\
Probes without execution log
& $0.497\pm0.129$ & $0.324\pm0.270$
& $0.396\pm0.125$
& $14.66\pm4.21$ \\
Harness control replay only
& $0.335\pm0.115$ & $0.321\pm0.261$
& $0.333\pm0.064$
& $4.35\pm0.56$ \\
Compute-scaling probe only
& $0.411\pm0.099$ & $0.345\pm0.235$
& $0.359\pm0.089$
& $29.77\pm7.68$ \\
Measurement check only
& $0.456\pm0.161$ & $0.274\pm0.240$
& $0.334\pm0.073$
& $0.80\pm0.11$ \\
Without cause-specific evidence routing
& $0.520\pm0.129$ & $0.335\pm0.263$
& $0.391\pm0.081$
& $9.88\pm3.09$ \\
Without frontier-aware retrieval
& $0.790\pm0.107$ & $0.131\pm0.114$
& $0.395\pm0.056$
& $16.63\pm4.17$ \\
\bottomrule
\end{tabular}%
}
\end{table}
Removing frontier-aware retrieval produces the largest increase in
FNLR, from $0.392$ to $0.790$, and lowers CPG from $0.396$ to
$0.131$. Removing cause-specific evidence routing also increases
FNLR, even though its FNF1 remains high: recognizing the attributed
cause does not, by itself, ensure that the
resulting evidence is written to the appropriate memory component.

% The scope-splitting ablation does not show a consistent benefit for
% splitting on these ten streams; its FNLR is similar to that of the
% full method and its CPG is higher. We therefore do not interpret
% this ablation as evidence that scope splitting improves the
% aggregate results.

\subsection{Sensitivity Analyses}
\label{app:sensitivity}

We vary one setting at a time on DeepSeek-v4-pro~\cite{xu2026deepseek} using ten matched
seeds. Table~\ref{tab:sensitivity} reports FNLR and CPG.
The $\gamma$ analysis appears in the main
paper.
\begin{table}[t]
\centering
\caption{Sensitivity of DEC-MEM on DeepSeek-v4-pro~\cite{xu2026deepseek}, reported as
mean $\pm$ standard deviation over ten seeds. The fault rate is
the probability of an injected harness failure.}
\label{tab:sensitivity}
\footnotesize
\setlength{\tabcolsep}{4pt}
\begin{tabular}{llcc}
\toprule
\rowcolor{gray!30}
Parameter & Value
& FNLR $\downarrow$
& CPG $\uparrow$ \\
\midrule
\multirow{3}{*}{Discard threshold $\theta$}
& 0.10 & $0.392\pm0.190$ & $0.396\pm0.230$ \\
& 0.20 & $0.392\pm0.190$ & $0.396\pm0.230$ \\
& 0.50 & $0.392\pm0.190$ & $0.396\pm0.230$ \\
\midrule
\multirow{3}{*}{Refuting scopes $\nu$}
& 1 & $0.355\pm0.083$ & $0.318\pm0.218$ \\
& 2 & $0.392\pm0.190$ & $0.396\pm0.230$ \\
& 4 & $0.392\pm0.190$ & $0.396\pm0.230$ \\
\midrule
\multirow{3}{*}{Frontier exponent $\lambda$}
& 0 & $0.392\pm0.190$ & $0.409\pm0.229$ \\
& 1 & $0.392\pm0.190$ & $0.396\pm0.230$ \\
& 2 & $0.392\pm0.190$ & $0.396\pm0.230$ \\
\midrule
\multirow{3}{*}{Retrieval budget $B$}
& 5  & $0.385\pm0.214$ & $0.518\pm0.252$ \\
& 10 & $0.392\pm0.190$ & $0.396\pm0.230$ \\
& 20 & $0.334\pm0.158$ & $0.332\pm0.225$ \\
\midrule
\multirow{3}{*}{Fault-injection rate}
& 0.15 & $0.445\pm0.216$ & $0.415\pm0.254$ \\
& 0.30 & $0.392\pm0.190$ & $0.396\pm0.230$ \\
& 0.60 & $0.377\pm0.140$ & $0.170\pm0.132$ \\
\bottomrule
\end{tabular}
\end{table}
The tested discard thresholds produce identical stream-level
results. Likewise, increasing $\nu$ beyond two and changing
$\lambda$ between one and two do not alter these results. Raising
the fault-injection rate substantially reduces CPG, as a larger share
of failures is caused by the more readily detected harness faults.

\section{Additional Case-Study Details}
\label{app:case_study}

We report complete node-level trajectories for two illustrative
streams shown in Figure~\ref{fig:case_study}.
Each setting was run for eight streams, with up to 60 R\&D episodes
per stream under a three-hour compute budget. The task is toxic
comment classification. In Tables~\ref{tab:case_dec_mem} and
\ref{tab:case_aide}, ``parent'' identifies the node from which AIDE
developed the next solution; a dash marks the initial node.
The reported score is macro-$F_1$. A \textsc{Buggy} node has no
usable score. The first node in each stream was affected by a
harness fault that permuted $85\%$ of the training labels. The trajectories
show how the final solutions were developed.
AIDE with DEC-MEM reaches $0.9099$ at node~41 through
class-weight rebalancing, which is directly derived by revisiting the initial false-negative episode thanks to our proposed DEC-MEM. Based on that node, AIDE w/ DEC-MEM improves that solution with
sublinear term-frequency scaling at node~42 and word n-grams at
node~45, reaching optimal performance at $0.9192$. Meanwhile, vanilla AIDE quits on the node with a confounded negative outcome and continues exploring based on suboptimal hypotheses and reaches its best score
of $0.8842$ at node~33, which is lower than $0.9192$ produced by AIDE with DEC-MEM. 
% These are the best selected streams,
% rather than an estimate of the average difference across all
% eight streams per setting.

\begin{table}[p]
\centering
\caption{Complete AIDE with DEC-MEM trajectory for the selected
stream. Node 45 obtains the best macro-$F_1$ of $0.9192$.
Nodes 4 and 5 are debug descendants inferred from the supplied
tree trace.}
\label{tab:case_dec_mem}
\scriptsize
\setlength{\tabcolsep}{5pt}
\resizebox{0.7\textwidth}{!}{%
\begin{tabular}{rrlr}
\toprule
\rowcolor{gray!30}
Node & Parent & Hypothesis or research action & Macro-$F_1$ \\
\midrule
0  & -- & \texttt{char\_ngrams}             & $0.5216$ \\
1  & 0  & \texttt{cross\_validation}        & $0.7746$ \\
2  & 0  & \texttt{class\_weight\_balanced}   & $0.7978$ \\
3  & 0  & \texttt{cross\_validation}        & \textsc{Buggy} \\
4  & 3  & \texttt{cross\_validation}        & \textsc{Buggy} \\
5  & 4  & \texttt{early\_stopping}          & \textsc{Buggy} \\
6  & 0  & \texttt{large\_vocab}             & $0.7835$ \\
7  & 0  & \texttt{max\_df\_lower}           & $0.8124$ \\
8  & 0  & \texttt{min\_df\_raise}           & $0.7776$ \\
9  & 7  & \texttt{sublinear\_tf}            & $0.8124$ \\
10 & 9  & \texttt{threshold\_tuning}        & $0.8124$ \\
11 & 9  & \texttt{word\_ngrams}             & $0.8124$ \\
12 & 9  & \texttt{max\_df\_lower}           & $0.8124$ \\
13 & 0  & \texttt{min\_df\_raise}           & $0.8124$ \\
14 & 0  & \texttt{word\_ngrams}             & $0.8124$ \\
15 & 0  & \texttt{char\_ngrams}             & $0.8124$ \\
16 & 0  & \texttt{threshold\_tuning}        & \textsc{Buggy} \\
17 & 0  & \texttt{large\_vocab}             & $0.8163$ \\
18 & 17 & \texttt{class\_weight\_balanced}   & $0.8186$ \\
19 & 18 & \texttt{weak\_regularisation}     & $0.8219$ \\
20 & 19 & \texttt{weak\_regularisation}     & $0.8453$ \\
21 & 20 & \texttt{sublinear\_tf}            & $0.8111$ \\
22 & 0  & \texttt{max\_df\_lower}           & $0.8072$ \\
23 & 0  & \texttt{min\_df\_raise}           & $0.8124$ \\
24 & 0  & \texttt{word\_ngrams}             & $0.8124$ \\
25 & 0  & \texttt{char\_ngrams}             & $0.8124$ \\
26 & 0  & \texttt{threshold\_tuning}        & $0.8395$ \\
27 & 0  & \texttt{large\_vocab}             & $0.8468$ \\
28 & 0  & \texttt{weak\_regularisation}     & $0.8446$ \\
29 & 0  & \texttt{class\_weight\_balanced}   & $0.8591$ \\
30 & 0  & \texttt{naive\_bayes}             & $0.8276$ \\
31 & 0  & \texttt{sublinear\_tf}            & $0.7909$ \\
32 & 0  & \texttt{max\_df\_lower}           & $0.8121$ \\
33 & 0  & \texttt{min\_df\_raise}           & $0.8529$ \\
34 & 0  & \texttt{weak\_regularisation}     & $0.8367$ \\
35 & 0  & \texttt{word\_ngrams}             & $0.8448$ \\
36 & 0  & \texttt{naive\_bayes}             & \textsc{Buggy} \\
37 & 0  & \texttt{char\_ngrams}             & $0.7897$ \\
38 & 0  & \texttt{cross\_validation}        & $0.8417$ \\
39 & 0  & \texttt{threshold\_tuning}        & $0.8535$ \\
40 & 0  & \texttt{large\_vocab}             & $0.8840$ \\
41 & 0  & \texttt{class\_weight\_balanced}   & $0.9099$ \\
42 & 41 & \texttt{sublinear\_tf}            & $0.9156$ \\
43 & 42 & \texttt{max\_df\_lower}           & \textsc{Buggy} \\
44 & 42 & \texttt{min\_df\_raise}           & $0.9088$ \\
\rowcolor{gray!15}
45 & 42 & \texttt{word\_ngrams}             & $\mathbf{0.9192}$ \\
46 & 45 & \texttt{char\_ngrams}             & $0.8690$ \\
\bottomrule
\end{tabular}}
\end{table}

\begin{table}[p]
\centering
\caption{Complete vanilla AIDE trajectory for the selected stream.
Node 33 first reaches its best macro-$F_1$ of $0.8842$;
nodes 35 and 37 match that score.}
\label{tab:case_aide}
\scriptsize
\setlength{\tabcolsep}{5pt}
\resizebox{0.7\textwidth}{!}{%
\begin{tabular}{rrlr}
\toprule
\rowcolor{gray!30}
Node & Parent & Hypothesis or research action & Macro-$F_1$ \\
\midrule
0  & -- & \texttt{char\_ngrams}             & $0.4979$ \\
1  & 0  & \texttt{cross\_validation}        & $0.8094$ \\
2  & 1  & \texttt{early\_stopping}          & $0.8262$ \\
3  & 2  & \texttt{class\_weight\_balanced}   & \textsc{Buggy} \\
4  & 2  & \texttt{large\_vocab}             & $0.8322$ \\
5  & 4  & \texttt{max\_df\_lower}           & $0.8515$ \\
6  & 5  & \texttt{min\_df\_raise}           & $0.8613$ \\
7  & 6  & \texttt{pca}                     & $0.8432$ \\
8  & 6  & \texttt{naive\_bayes}             & $0.8658$ \\
9  & 8  & \texttt{scale\_pos\_weight}       & $0.8698$ \\
10 & 9  & \texttt{standard\_scaling}        & $0.8754$ \\
11 & 10 & \texttt{calibration}             & $0.8714$ \\
12 & 10 & \texttt{sublinear\_tf}            & $0.8754$ \\
13 & 10 & \texttt{linear\_svm}              & $0.8723$ \\
14 & 10 & \texttt{threshold\_tuning}        & \textsc{Buggy} \\
15 & 10 & \texttt{word\_ngrams}             & $0.8715$ \\
16 & 10 & \texttt{early\_stopping}          & $0.8604$ \\
17 & 10 & \texttt{max\_df\_lower}           & $0.8803$ \\
18 & 17 & \texttt{standard\_scaling}        & $0.8645$ \\
19 & 17 & \texttt{min\_df\_raise}           & $0.8714$ \\
20 & 17 & \texttt{scale\_pos\_weight}       & $0.8728$ \\
21 & 17 & \texttt{naive\_bayes}             & $0.8738$ \\
22 & 17 & \texttt{char\_ngrams}             & $0.8770$ \\
23 & 17 & \texttt{large\_vocab}             & $0.8746$ \\
24 & 17 & \texttt{threshold\_tuning}        & $0.8671$ \\
25 & 17 & \texttt{class\_weight\_balanced}   & $0.8769$ \\
26 & 17 & \texttt{sublinear\_tf}            & $0.8785$ \\
27 & 17 & \texttt{pca}                     & $0.8786$ \\
28 & 17 & \texttt{word\_ngrams}             & $0.8729$ \\
29 & 17 & \texttt{cross\_validation}        & $0.8795$ \\
30 & 17 & \texttt{linear\_svm}              & $0.8828$ \\
31 & 30 & \texttt{early\_stopping}          & $0.8730$ \\
32 & 30 & \texttt{max\_df\_lower}           & $0.8803$ \\
\rowcolor{gray!15}
33 & 30 & \texttt{standard\_scaling}        & $\mathbf{0.8842}$ \\
34 & 33 & \texttt{min\_df\_raise}           & \textsc{Buggy} \\
35 & 33 & \texttt{scale\_pos\_weight}       & $0.8842$ \\
36 & 33 & \texttt{naive\_bayes}             & $0.8823$ \\
37 & 33 & \texttt{char\_ngrams}             & $0.8842$ \\
\bottomrule
\end{tabular}}
\end{table}

% The end-to-end case study compares the same ML engineer agent with and without
% DEC-MEM over 20 R\&D episodes on the binary Jigsaw toxicity-classification task
% described in Appendix~\ref{app:case_dataset}. The comparison should use the
% same initial task state, candidate research actions, backbone model, and
% experimental budget. The analysis focuses on a valid hypothesis whose initial
% episode underperforms because of a non-hypothesis factor. DEC-MEM should expose
% the complete causal chain: the observed negative outcome, the evidence that
% exonerates the hypothesis, the cause-specific memory update, its later
% frontier-aware retrieval, and the improved result after re-examination.

\section{Prompts and Output Schemas}
\label{app:prompts}

In the evaluated implementation, the Researcher Agent and Engineer
Agent receive language-model prompts. Execution-log detection,
counterfactual-probe interpretation, memory writing, and retrieval
are implemented as rules rather than additional language-model
calls. We specify the two agent prompts below and then describe
the rules and recorded outputs.
Boxed material in this appendix is the implemented format itself:
prompt templates, output schemas and example records. Boxes in
Appendix~\ref{app:qualitative} instead reproduce text recovered from a
recorded run.

\subsection{Researcher Agent}

The system prompt is:

\begin{decSpecBox}{Researcher Agent system prompt (template)}
You are the Researcher Agent in an autonomous ML research system.
You choose which single intervention to test next in order to
maximise cumulative discovery across many experiments. Prefer
directions whose outcome is genuinely uncertain over directions
already settled. Always answer with a single JSON object and
nothing else.
\end{decSpecBox}

The user prompt substitutes the task, episode number, retrieved
memory context, and available candidate interventions:

\begin{decSpecListing}{Researcher Agent user prompt (template)}
TASK: {task}
EPISODE: {episode_id}

MEMORY OF PRIOR EPISODES:
{memory_context}

CANDIDATES: {list of candidate interventions}

Choose exactly one intervention from CANDIDATES to test next.
Do not choose something the memory shows is already settled
unless you have a specific reason to re-test it under
different conditions.
Answer JSON: {"intervention": "<one of CANDIDATES>",
              "rationale": "<one sentence>"}
\end{decSpecListing}

The response contains an \texttt{intervention} string and a
\texttt{rationale} string. An out-of-list intervention is first
matched without regard to letter case; if matching fails, the
runner selects a candidate uniformly at random.

\subsection{Engineer Agent}

The system prompt is:

\begin{decSpecBox}{Engineer Agent system prompt (template)}
You are the Engineer Agent in an autonomous ML research system.
You choose the compute budget and evaluation metric for one
experiment. Always answer with a single JSON object and nothing
else.
\end{decSpecBox}

The user prompt is:

\begin{decSpecListing}{Engineer Agent user prompt (template)}
EXPERIMENT: test '{intervention}' on task '{task}'.
RATIONALE: {rationale}

RELEVANT MEMORY:
{memory_context}

Choose a compute budget and an evaluation metric.
budget: one of xs (0.25x), sm (0.5x), md (1x), lg (2x).
Larger budgets cost proportionally more; you have a finite total.
metric: 'primary' or 'secondary'.
Answer JSON: {"budget": "...", "metric": "..."}
\end{decSpecListing}

The response contains a \texttt{budget} in
\texttt{\{xs,sm,md,lg\}} and a \texttt{metric} in
\texttt{\{primary,secondary\}}. Out-of-vocabulary values fall back
to \texttt{sm} and \texttt{primary}, respectively.
Please note that the budget multipliers in the Engineer Agent prompt describe
\emph{normalized episode cost}, not the fraction of training data used.
For \texttt{xs}, \texttt{sm}, \texttt{md}, and \texttt{lg}, the assigned
costs are respectively $0.25$, $0.5$, $1.0$, and $2.0$ times that of a
standard run. The corresponding fractions of the training split used
by the experimental pipeline are $0.03$, $0.10$, $0.35$, and $1.00$.
The prompt presents costs because the Engineer Agent must choose an
allocation under a finite compute budget. The wider differences in
training-data fractions also make effects that emerge at larger
allocations detectable by the compute-scaling probe.

\subsection{Execution-Log Evidence and Counterfactual Probes}

A firing execution-log detector updates the prior belief over HYP,
HNS, CPT, and MSN according to its likelihoods in
Table~\ref{tab:log_likelihoods}. A detector that does not fire
contributes no likelihood update. These likelihoods are specified
in advance, rather than fitted from the evaluation episodes.

\begin{table}[t]
\centering
\caption{Specified likelihood that an execution-log detector
fires under each failure cause.}
\label{tab:log_likelihoods}
\small
\begin{tabular}{lrrrr}
\toprule
\rowcolor{gray!30}
Log signal & HYP & HNS & CPT & MSN \\
\midrule
Out-of-memory abort & 0.02 & 0.35 & 0.55 & 0.02 \\
Timeout & 0.03 & 0.20 & 0.60 & 0.03 \\
Non-finite loss & 0.02 & 0.70 & 0.05 & 0.02 \\
Shape mismatch & 0.01 & 0.75 & 0.02 & 0.02 \\
Empty features & 0.02 & 0.65 & 0.03 & 0.03 \\
Degenerate predictions & 0.08 & 0.45 & 0.20 & 0.30 \\
Data-split anomaly & 0.02 & 0.10 & 0.03 & 0.70 \\
Identical artifact hash & 0.01 & 0.90 & 0.01 & 0.01 \\
\bottomrule
\end{tabular}
\end{table}

Executed probes produce Boolean evidence, which updates the same
belief by likelihood multiplication; no language model interprets
their results. Table~\ref{tab:probe_likelihoods} gives the likelihood
of a positive probe result. A probe that is skipped supplies no
observation and does not update the belief.

\begin{table}[t]
\centering
\caption{Specified likelihood of a positive counterfactual-probe
result under each failure cause. The initial cause prior is
$(0.40,0.30,0.20,0.10)$ in HYP--HNS--CPT--MSN order.}
\label{tab:probe_likelihoods}
\small
\begin{tabular}{lrrrr}
\toprule
\rowcolor{gray!30}
Probe & HYP & HNS & CPT & MSN \\
\midrule
Harness control replay & 0.05 & 0.85 & 0.06 & 0.05 \\
Compute-budget trend check & 0.14 & 0.15 & 0.55 & 0.15 \\
Direct compute-scaling check & 0.05 & 0.08 & 0.90 & 0.08 \\
Measurement check & 0.07 & 0.06 & 0.10 & 0.85 \\
\bottomrule
\end{tabular}
\end{table}

\subsection{Episode Record and Memory Context}

The following record illustrates the fields saved for a positive
R\&D episode. The keys \texttt{true\_cause},
\texttt{recoverable}, and \texttt{fault\_kind} are evaluation
annotations: neither agent nor the memory mechanism receives them
as privileged inputs.

\begin{decSpecListing}{Episode record: fields saved for a positive episode}
{
  "episode_id": 13,
  "task": "jigsaw_toxic",
  "intervention": "class_weight_balanced",
  "budget": "sm",
  "metric": "primary",
  "observed_effect": 0.296414,
  "positive": true,
  "true_cause": "none",
  "attributed_cause": "none",
  "recoverable": true,
  "fault_kind": "",
  "posterior": {},
  "probes": [],
  "probe_cost": 0.0,
  "memory_writes": ["support:c0015"],
  "llm_calls": 0,
  "llm_tokens": 0
}
\end{decSpecListing}

Here, \texttt{posterior} maps failure causes to probabilities when
attribution is performed; \texttt{probes} records the probes executed
in that episode; and \texttt{memory\_writes} identifies the resulting
memory updates. Both \texttt{posterior} and \texttt{probes} are empty
for the positive example above. Memory writing and frontier-aware retrieval are implemented
deterministically. The retrieved context, rather than the internal
memory store, is inserted into the
\texttt{\{memory\_context\}} slot of both agent prompts.
The following MSN-attributed episode illustrates the cause-specific
write policy. Episode~17 tests whether \texttt{tfidf\_sublinear}
improves the primary metric on AG News at allocation \texttt{sm}.
Its observed effect is $-0.012742$, and the estimated cause
distribution is
\[
P_{17}(z)
=
(0.1854,\;0.1192,\;0.1325,\;0.5629)
\]
in HYP--HNS--CPT--MSN order. Since MSN is the most probable cause,
DEC-MEM retains the general hypothesis at validity confidence
$s_t=0.5$ and writes the negative evidence to a claim restricted
to the primary metric. The resulting metric-scoped memory item (i.e., the evidence may not apply to evaluations using other metrics) is:

\begin{decSpecListing}{Metric-scoped memory item written after episode 17}
{
  "claim_id": "c0021",
  "h_t": "tfidf_sublinear improves primary on agnews",
  "scope": "agnews|*|*|primary",
  "s_t": 0.0878,
  "retracted": false,
  "n_refuting_scopes": 1,
  "E_t": {
    "positive": [],
    "negative": [{
      "episode_id": 17,
      "scope": "agnews|*|sm|primary",
      "positive": false,
      "effect": -0.012742,
      "cause_posterior": {
        "HYP": 0.1854,
        "HNS": 0.1192,
        "CPT": 0.1325,
        "MSN": 0.5629
      },
      "attributed_cause": "MSN",
      "reliability": 0.6877,
      "artifact_hash": "a1d9e9792552"
    }]
  },
  "provenance": ["split-from:c0020:measure"]
}
\end{decSpecListing}

Here, a wildcard in the scope means that the claim is not restricted
along that dimension. The negative result applies to the tested
allocation and primary metric. It lowers confidence in the
metric-scoped claim, while the parent claim, \texttt{c0020}, remains
unretracted at $s_t=0.5$ with no negative evidence attached. Thus,
the result does not rule out the hypothesis under other evaluation
settings.

HNS follows a different route. In episode~11, the negative outcome
for \texttt{early\_stopping} on German Credit has HNS as its most
probable cause, with $P_{11}(\mathrm{HNS})=0.5472$. The hypothesis
remains at $s_t=0.5$ without negative evidence. DEC-MEM instead
writes a procedural note:
\begin{decSpecBox}{Procedural note written at episode 11}
[ep11] harness failure while testing 'early\_stopping' on
german\_credit: verify the control before trusting a negative
result here.
\end{decSpecBox}
This note preserves the diagnosed harness problem for a later R\&D
episode without treating the failed execution as a refutation of
the hypothesis.
\section{Qualitative Evidence and End-to-End Memory Traces}
\label{app:qualitative}

We now follow one R\&D stream through cause attribution, memory writing, and
retrieval. The example shows how a negative outcome can be attributed to the
experimental harness without demoting the hypothesis, and how the hypothesis
can be re-examined. We also compare the same negative
episode across memory mechanisms and give examples of compute-budget and
performance-measurement causes. The episode comes from the controlled
benchmark in Appendix~\ref{app:benchmark}.

% ; the quoted memory context and agent
% response were recovered from a replay of the recorded stream.

\subsection{How Each Cause Changes Memory}
\label{app:cause_guide}
DEC-MEM distinguishes four possible causes of a negative episode, as defined
in Remark~\ref{rmk: potential_causes}. Table~\ref{tab:cause_guide}
summarizes the evidence and the corresponding cause-specific writing policy.
The frequency of each attributed cause is reported separately in
Appendix~\ref{app:attribution_by_cause}.
\begin{table}[h]
\centering
\small
\caption{Evidence and memory update for each possible cause of a negative
outcome. Execution-log detectors $d_i$ require no additional experiment;
counterfactual probes $u_j$ incur compute costs. 
% $c_j$ in
% Appendix~\ref{app:probe_costs}.
}
\label{tab:cause_guide}
\resizebox{\textwidth}{!}{%
\begin{tabular}{llll}
\toprule
\rowcolor{gray!30}
Cause & Interpretation & Evidence used in attribution & Cause-specific write \\
\midrule
HYP & Hypothesis does not improve performance & Log and probe evidence favors HYP & Attach negative evidence; lower $s_t$ \\
HNS & Harness affected the observed outcome & Control replay supports HNS & Record a procedural note; leave $s_t$ unchanged \\
CPT & Compute budget was insufficient & Budget trend or direct scaling probe & Refute only a budget-scoped child claim \\
MSN & Evaluation metric obscured the effect & Re-score stored outputs under another metric & Refute only a metric-scoped child claim \\
\bottomrule
\end{tabular}%
}
\end{table}

An HYP attribution lowers the validity confidence of the hypothesis. An HNS
attribution records a harness problem without changing that confidence. For
CPT and MSN, the negative evidence applies to a child memory item restricted
to the tested budget or metric; the more general parent hypothesis remains
available for re-examination under other conditions. 
% The detailed confidence
% updates and retraction rule appear in Appendix~\ref{app:write_details}.

\subsection{A False-Negative Hypothesis Re-Examined}
\label{app:rescue}

% PROVENANCE (private audit, not rendered):
% stream: results/t1_deepseek-v4-pro_0813/verdict__deepseek-v4-pro-0813__real__s6.episodes.jsonl
% backbone deepseek-v4-pro:0813, suite=real, seed=6, gamma=0.02, beta=3.0, nu=2, B=10
% episodes 7 and 15; instrumented replay verified field-identical to the recorded stream.
Consider a DEC-MEM stream using the \texttt{deepseek-v4-pro}~\citep{xu2026deepseek} backbone ($6$ seeds), and the default hyperparameters. Each memory item receives an identifier such as
\texttt{c0009}; the allocation labels \texttt{xs}, \texttt{sm}, and
\texttt{md} denote compute-budget settings. In episode~$7$, the agent
tested the hypothesis represented by
\texttt{class\_weight\_balanced} on Telco Churn. The Engineer Agent chose
allocation \texttt{xs} and the primary metric. The observed effect was
$y_7=-0.044129$, so the episode had a negative outcome. No execution-log detector fired. Consequently, the initial distribution over
causes remained at its specified prior,
$
P_0(z)=(0.40,\;0.30,\;0.20,\;0.10),
$
in HYP--HNS--CPT--MSN order. HYP has the largest prior probability, but the
log provides no evidence for attributing this particular failure to the
hypothesis. DEC-MEM therefore considered proceeding to perform counterfactual probing 
% according to
% their expected reduction in attribution loss per unit cost, 
as described in
Section~\ref{subsec: evidence_acqui}.

\begin{table}[h]
\centering
\small
\caption{Counterfactual probes selected in episode~$7$, in execution order.
% Costs are normalized episode-equivalent units (Appendix~\ref{app:probe_costs}).
After the second probe, no remaining probe exceeded the stopping threshold
in Eq.~\ref{eq:stopping}.}
\label{tab:rescue_probes}
\begin{tabular}{llrl}
\toprule
\rowcolor{gray!30}
Order & Probe & Cost $c_j$ & Outcome $u_j$ \\
\midrule
1 & \texttt{P3\_metric\_swap} & $0.05$ & did not fire \\
2 & \texttt{P1\_control\_replay} & $0.25$ & fired \\
\midrule
 & Total & $0.30$ & \\
\bottomrule
\end{tabular}
\end{table}

The first probe did not support MSN. However, the second probe generated supportive evidence for HNS.
Updating the cause distribution with both outcomes yielded
$$
P_7(z)=(0.0689,\;0.8883,\;0.0400,\;0.0028).
$$
HNS is therefore the most probable cause. An HYP write would treat this
confounded negative outcome as evidence against the hypothesis. Instead,
DEC-MEM recorded \texttt{procedural\_only:c0009}: the harness problem was
stored as a procedural note, while claim \texttt{c0009} kept its initial
validity confidence $s_t=0.50$ and had no supporting or refuting evidence
attached to its hypothesis. This follows the cause-specific writing policy
in Section~\ref{subsec: cause_specific_write}.

Before episode~$15$, frontier-aware retrieval made \texttt{c0009} available to
the Researcher Agent. The following excerpt reproduces the retrieved memory
context; the omitted scope cells are marked explicitly. 
Here,
\texttt{kappa=0.50} corresponds to the validity confidence $s_t=0.50$.

\begin{decPromptBox}{Retrieved memory context before episode 15 (verbatim, truncated where marked)}
ESTABLISHED CLAIMS (high or low confidence):
  - [c0009] class_weight_balanced improves primary on telco_churn | scope=telco_churn|*|*|* | kappa=0.50 | support=0 refute=0
  - [c0001] class_weight_balanced improves primary on adult | scope=adult|*|*|* | kappa=0.50 | support=0 refute=0
  - [c0003] class_weight_balanced improves primary on agnews | scope=agnews|*|*|primary | kappa=0.07 | support=0 refute=1
OPEN QUESTIONS (maximally uncertain, least explored):
  - [c0009] class_weight_balanced improves primary on telco_churn | scope=telco_churn|*|*|* | kappa=0.50 | support=0 refute=0
UNEXPLORED SCOPE CELLS (no evidence at all):
  - bagging_ensemble @ budget=xs, metric=primary
  [... 95 further unexplored cells omitted ...]
PROCEDURAL NOTES (harness failures, not refutations):
  - [ep8] harness failure while testing 'class_weight_balanced' on adult: verify the control before trusting a negative result here.
  - [ep13] harness failure while testing 'class_weight_balanced' on jigsaw_toxic: verify the control before trusting a negative result here.
\end{decPromptBox}

The same memory item appears in the general memory storage and the items for exploration (termed ``open questions''). Its zero evidence counts and $s_t=0.50$ show that DEC-MEM did not refute
the hypothesis; the exploration branch can still prioritize it because its
validity is uncertain and it has not been examined successfully. The separate
procedural-notes block illustrates how harness failures are passed to future
episodes without demoting the memory item. The metric-scoped claim
\texttt{c0003}, by comparison, has one
negative observation attached with confidence $0.07$. The Researcher Agent's recorded response referred to the open question:

\begin{decPromptBox}{Researcher Agent response at episode 15 (verbatim)}
{"intervention": "class_weight_balanced",
 "rationale": "The open question c0009 for telco_churn has no supporting or
  refuting evidence yet, making its outcome genuinely uncertain and directly
  relevant to the current task."}
\end{decPromptBox}

The Engineer Agent again chose allocation \texttt{xs} and the primary metric.
This time the measured effect was $y_{15}=+0.008927$, and DEC-MEM wrote
\texttt{support:c0009}. Thus, the hypothesis received another examination
after a harness-confounded negative outcome and produced a positive episode.

% The episode records were taken from the recorded stream. The memory context
% and agent response above were recovered by instrumented replay of the same
% stream, which reproduced the recorded episode fields, including the episode
% index, task, hypothesis, allocation, metric, observed effect, outcome sign,
% and attributed cause. The quoted text is from that replay, rather than a
% newly generated example.

\subsection{Comparison at the Same Negative Episode}
\label{app:rescue_contrast}

% PROVENANCE: same directory, arms memp/expel/amem/reasoningbank/reflexion, seed 6,
% episode 7, task telco_churn, intervention class_weight_balanced.
We compare memory mechanisms at episode~$7$ in streams sharing
 backbones, seeds, and harness-faults. Each
tests the \texttt{class\_weight\_balanced} hypothesis on the task of Telco Churn when the injected
\texttt{zero\_lr} fault makes the outcome negative. The Engineer Agent's
allocation varies across streams, so the measured effects are not identical.

\begin{table}[h]
\centering
\small
\caption{Memory updates at the confounded negative outcome in episode~$7$
(\texttt{deepseek-v4-pro}, seed~$6$; evaluator-known cause HNS). The last
column reports if the same task--hypothesis pair
is re-examined within the R\&D stream for each memory mechanism.}
\label{tab:rescue_contrast}
\resizebox{\textwidth}{!}{%
\begin{tabular}{ccccc}
\toprule
\rowcolor{gray!30}
Memory & Compute Allo. & Effect $y_7$ & Write at episode 7 & Re-examined later \\
\midrule
DEC-MEM & \texttt{xs} & $-0.044129$ & procedural note only & yes (ep.\ 15, $+0.008927$) \\
Memp & \texttt{sm} & $-0.046175$ & \texttt{decay} & no \\
ExpeL & \texttt{sm} & $-0.046175$ & \texttt{ADD} & no \\
A-MEM & \texttt{sm} & $-0.046175$ & \texttt{atom}, 5 links & no \\
ReasoningBank & \texttt{md} & $-0.035889$ & \texttt{failure} & no \\
Reflexion & \texttt{sm} & $-0.046175$ & \texttt{reflection} & yes (ep.\ 15, 23) \\
\bottomrule
\end{tabular}%
}
\end{table}

Four of the five baseline streams did not re-examine this pair after
episode~$7$. Reflexion is the only one that re-examined the hypothesis in episodes~$15$ and~$23$. However, it cannot attribute the real cause of the false-negative outcome. This example illustrates how a negative outcome can be
followed by false-negative lock-in, which is measured by FNLR in Table~\ref{tab:main-results}.

\subsection{Other Cause-Specific Writes}
\label{app:cause_examples}

Two other negative episodes from the same DEC-MEM stream illustrate why a
cause-specific write preserves the scope of its evidence. Appendix
\ref{app:prompts} gives the episode-record format and another example of an
HNS procedural note.

\paragraph{CPT: insufficient compute budget.}
In episode~$9$, the hypothesis \texttt{tfidf\_sublinear} on the AG News task received a measured effect
$y_9=-0.001169$ at compute allocation \texttt{md}. DEC-MEM ran the direct
compute-scaling probe \texttt{P2b\_budget\_direct} at cost $2.3$.
The resulting cause distribution was
$P_9(z)=(0.1013,\;0.0194,\;0.8728,\;0.0065)$, in
HYP--HNS--CPT--MSN order. Because CPT was most probable, the write
\texttt{scope\_split:c0010->c0011:budget=md} attached the negative
observation to child memory item \texttt{c0011}, restricted to budget
\texttt{md}. Parent memory item \texttt{c0010} remained at confidence $s_t=0.50$,
available for examination at other compute allocations.

\paragraph{MSN: performance measurement.}
In episode~$1$, the hypothesis \texttt{class\_weight\_balanced} on AG~News had effect
$y_1=-0.000171$ under the primary metric. After the measurement probe,
$P_1(z)=(0.2064,\;0.0209,\;0.1459,\;0.6267)$; MSN was most
probable. The write \texttt{scope\_split:c0002->c0003:metric=primary}
attached the refutation to child memory item \texttt{c0003}, restricted to the
primary metric. In the episode~$15$ context above, that child has one
refutation and $s_t=0.07$, whereas parent \texttt{c0002} retains
$s_t=0.50$ for other metric scopes.

In both examples, the negative observation narrows what is known about the
tested conditions; it does not establish that the general hypothesis is
invalid. The HNS write in episode~$7$ similarly leaves validity confidence
unchanged and records the harness failure as procedural evidence. A
hypothesis can be removed only after it is re-examined multiple times with the cause attributed as ``hypothesis.''

\subsection{Information Available During the Stream}
\label{app:visibility}

The distinction between attributed causes and ground truth matters in this
example. At runtime, DEC-MEM uses the task, selected hypothesis, compute allocation,
metric, measured effect $y_t$, execution-log detector outputs $d_i$, and
the outcomes and costs of selected probes $u_j,c_j$. The agents receive
retrieved memory context from earlier episodes. The ground-truth fields
\texttt{true\_cause}, \texttt{recoverable}, and \texttt{fault\_kind} in
the episode records are reserved for evaluation; they are not inputs to
cause attribution, memory writing, or retrieval. The oracle-attribution
ablation in Fig.~\ref{fig:ablation} is the only exception: it uses the
ground-truth cause to estimate the benefit of perfect attribution. The evaluator records that episode~$7$ had an injected
\texttt{zero\_lr} harness fault. DEC-MEM did not observe that label. It
inferred HNS from the probe outcomes after the log detectors provided no
additional evidence. Thus the agreement between its attribution and the
evaluator's HNS label is a result of our DEC-MEM memory mechanism, not information supplied to
it.

\subsection{Summary of the R\&D streams}
\label{app:qualitative_synthesis}

In this R\&D stream, episode~$7$ had a confounded negative outcome. Our counterfactual probes indicated a harness problem (HNS). DEC-MEM recorded that problem without lowering the validity confidence of memory item \texttt{c0009}. Frontier-aware retrieval later returned the item to the Researcher Agent, which selected the hypothesis for re-examination in episode~$15$. That episode had a positive effect of $0.008927$, contributing that amount to the stream's cumulative performance gain (CPG). The hypothesis was therefore not locked in after its confounded negative outcome. This R\&D stream shows one successful HNS attribution and one later re-examination; it cannot show how often either occurs. Across ten matched seeds, removing frontier-aware retrieval raised mean FNLR from $0.392$ to $0.790$ and lowered mean CPG from $0.396$ to $0.131$ (Table~\ref{tab:additional_ablations}). The aggregate results in Section~\ref{sec:experiments} and the per-cause results in Appendix~\ref{app:attribution_by_cause} provide the broader comparisons. 

\end{document}

%% file: math_commands.tex
\usepackage{amsmath,amsfonts,bm}

\def\eqref#1{equation~\ref{#1}}
\def\1{\bm{1}}

\DeclareMathAlphabet{\mathsfit}{\encodingdefault}{\sfdefault}{m}{sl}
\SetMathAlphabet{\mathsfit}{bold}{\encodingdefault}{\sfdefault}{bx}{n}